\documentclass[11pt]{article}

\usepackage[preprint]{acl}

\usepackage{times}
\usepackage{latexsym}
\usepackage[T1]{fontenc}
\usepackage[utf8]{inputenc}
\usepackage{microtype}
\usepackage{inconsolata}
\usepackage{graphicx}

\usepackage{amsmath,amssymb}
\usepackage{booktabs}
\usepackage{subcaption}
\usepackage[most]{tcolorbox}
\usepackage{xspace}
\newcommand{\msd}[2]{#1$_{\pm#2}$}
\providecommand{\comment}[1]{}% ACL port: \comment is not predefined outside the ICLR style
\renewcommand{\comment}[1]{\textcolor{red}{[Comment: #1]}}
\graphicspath{{figures/}}

\newcommand{\mask}{[\textsc{mask}]\xspace}

\title{Where, When, and How to Steer Diffusion Language Models}

\author{%
\normalsize\mdseries
\textbf{Simone Petruzzi\textsuperscript{1}}\quad
\textbf{Maximo Rulli\textsuperscript{1}}\quad
\textbf{Asia Beatrice Uboldi\textsuperscript{2}}
\\[0.35em]
\normalsize
\textbf{André F. T. Martins\textsuperscript{3}}\quad
\textbf{Simone Scardapane\textsuperscript{1}}\quad
\textbf{Giuseppe Attanasio\textsuperscript{3}}
\\[1.25em]
\normalsize
\textsuperscript{1}Sapienza University of Rome \quad
\textsuperscript{2}Fastweb \quad 
\textsuperscript{3}Instituto Superior Técnico, Universidade de Lisboa 
}

\begin{document}

\maketitle
\begin{abstract}
% Source: writers/corrective_pass_writing_1_v2.md (corrective pass after sentiment audit; approved by Simone 2026-08-31)

Activation steering edits language model generations without additional training. 
Compared to autoregressive models, diffusion language models (DLMs) work by unmasking tokens over multiple denoising steps; thus, steering algorithms require simultaneously choosing \textit{where} to intervene (prompt, committed, or masked tokens), \textit{when} (at which denoising step), and \textit{how} (in what direction and with what magnitude).
Prior work either fixes these choices by design, tests them in isolation, or evaluates methods under different protocols, leaving it open which choice most affects performance. We study all three systematically. We adapt contextual linear activation steering (CLAS) to DLMs, learning steering strength from hidden states via masked denoising, with one recipe per task, model, and region, so regions and schedules compare without retuning. On two DLM families and four tasks, prompt tokens carry most of the effect. The strength is flat along denoising: reading after part of the response is committed suffices. The learned strength matches or beats a constant tuned by grid search. The resulting configuration matches or outperforms three published methods in most conditions.

\end{abstract}

\section{Introduction}\label{sec:intro}

% contesto
Activation steering is an established, training-free technique for editing language model behavior \citep{actadd} with proven applications, including shifting sentiment, reducing hallucination, and enforcing instructions \citep{caa, stolfo}.
Most often, steering happens through simple vector arithmetic: after choosing a direction and magnitude, those are added to the model's activations at inference time.
For autoregressive language models, things are straightforward. One can either select a static direction and magnitude through
validation sets \cite{actadd} or learn them \textit{in context}, e.g., with contextual linear activation steering (CLAS), which makes the magnitude a function of the activation itself \citep{clas}.

However, the landscape for masked diffusion language models (DLMs) is much more diverse. A DLM does not generate text left to right; instead, it unmasks tokens over a series of denoising steps, each holding the prompt, committed (already unmasked) response tokens, and masked tokens, and using bidirectional attention. 
Therefore, \textit{steering a DLM requires three distinct choices:} where to intervene, when (at which denoising step), and---as in the autoregressive setting---how (i.e., in which direction and magnitude).
Recent research has addressed these dimensions sparsely.
The \textit{where} and \textit{when} are frequently fixed by design. Existing evaluations test a single design choice within a single method \citep{shnaidman2025refusal,avrahami2026ilrr,zhou2026steeringwithoutbreaking}, and none disentangles the effects on prompt, masked, or committed tokens.
Moreover, existing steering DLM methods are not evaluated under a shared protocol, with the same set of tasks and models. 
% across different tasks and models, with only the optimal transport study \citep{otsteering2026} providing a direct baseline comparison. 
Consequently, it remains unclear which of the three design choices drives performance gains, and how these previous approaches perform under a unified protocol.

\begin{figure*}[!t]
    \centering
    \includegraphics[width=1\textwidth]{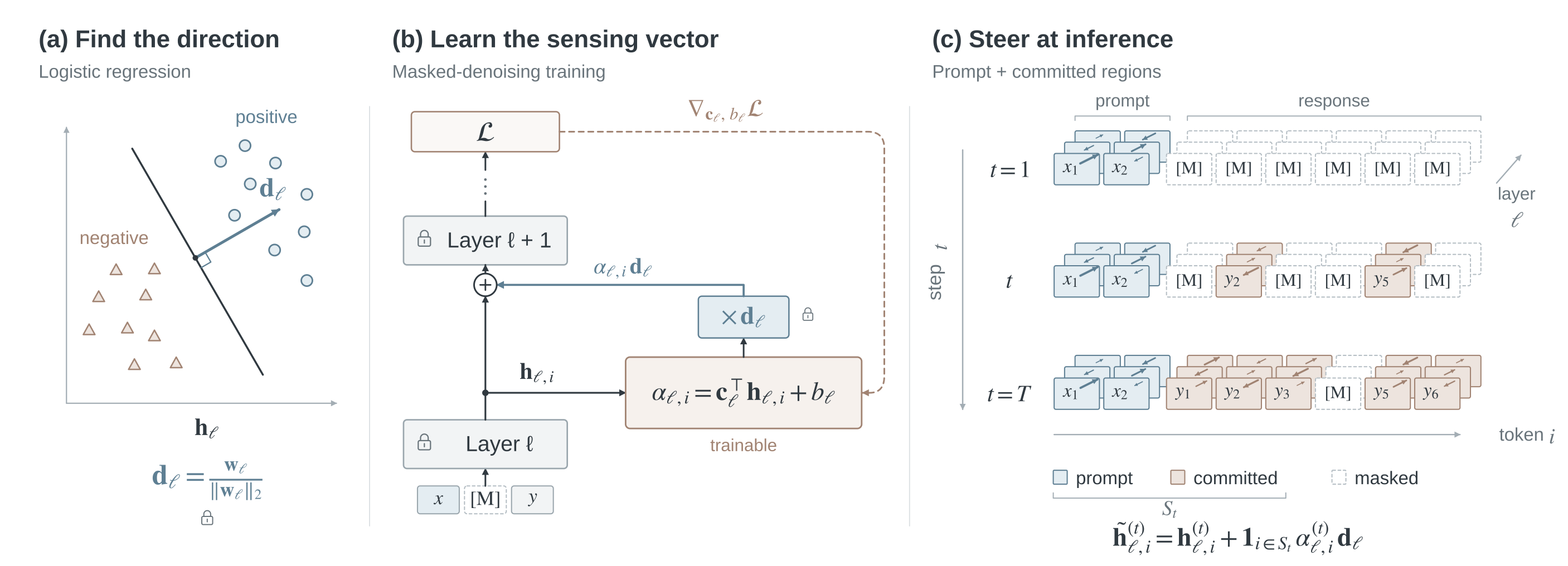}
    \caption{Overview of the method. (a) Each layer's direction $d_\ell$ is fixed from contrastive pairs (normalised linear-probe weight). (b) A sensing vector $c_\ell$ and bias $b_\ell$ read the strength $\alpha_{\ell,i}$ from each token's hidden state, and the perturbation $\alpha_{\ell,i} d_\ell$ enters the residual stream before the next layer. The model stays frozen, the prompt $x$ remains visible, the completion $y$ is partially masked, and the loss reconstructs the masked tokens (Section~\ref{sec:training}). (c) At inference, the perturbation is added at every layer and denoising step to positions in the steered set $\mathcal{S}_t$.}
    \label{fig:generation}
\end{figure*}

In this work, we propose a systematic evaluation across the \textit{where}, \textit{when}, and \textit{how} axes of steering DLMs.
We (\textit{i}) ablate token targets by restricting steering to the prompt, committed tokens, or masked tokens (where); (\textit{ii}) study the dynamics of steering strength across denoising (when); (\textit{iii}) investigate the effect of constant and dynamic, contextual strength (how).
To enable a fair comparison across conditions, we adapt CLAS \citep{clas} to DLMs; the method requires no retuning of direction or strength, so we can vary the steered region and the step schedule under one recipe, with no per-condition grid search (Figure~\ref{fig:generation}).
To investigate these dimensions, we conduct an extensive empirical analysis across two state-of-the-art DLMs (LLaDA \citep{llada2025} and Dream \citep{dream2025}), four language tasks (factual knowledge, math and reasoning, machine translation (MT), and sentiment rewriting), and three steering methods (transport maps \citep{otsteering2026}, reference-based refinement \citep{avrahami2026ilrr}, and scheduled steering \citep{zhou2026steeringwithoutbreaking}) plus our CLAS adaptation.

% Steering the prompt tokens is most consequential, bringing the largest benefits across tasks and well beyond steering through masked or committed tokens. Moreover, we discover that the learned steering strength varies minimally across denoising steps, suggesting that expensive step-wise recomputation is savable overhead. Interestingly though, we also show that this steady state is reached soon after a few tokens have been committed---using the learned strength at step zero is detrimental---and outscores a validation-tuned, static scalar value as common in literature.
% By compiling these findings into a unified steering method, we match or outperform existing approaches in all but one experimental condition, which we attribute to \ga{@simo pls end this sentence}.

Our findings clearly indicate the \textit{where} and \textit{when}.
Steering prompt tokens alone matches full-sequence steering on factual knowledge, math, and MT and recovers most of the gain on sentiment rewriting. Steering committed or masked tokens adds little or nothing beyond that. 
The learned steering strength varies little across denoising steps and depends mainly on the input. Freezing it mid-denoising matches step-wise recomputation, which removes a costly overhead. However, freezing it at step zero, before committing any token, harms sentiment rewriting. 
Moreover, the learned strength through CLAS matches or outperforms a constant scalar tuned by exhaustive grid search, the standard choice in prior work \citep{actadd,caa,zhou2026steeringwithoutbreaking,diandaru2026timpateks,dlmscope2026}. Combining these findings yields a single steering method that matches or outperforms all baselines in most experimental conditions. The margins narrow in two regimes: on sentiment rewriting, where reference-based refinement matches our approach only when given an oracle reference for each input, and on Dream arithmetic reasoning, where feature scheduling still holds an advantage.

Our main contributions are as follows:
\begin{itemize}
  %\item We introduce a learned, dynamic steering mechanism to discrete diffusion language models trained via a masked denoising objective while keeping the underlying model frozen. \ga{this contribution should more like "we adapt CLAS to DLMs to conduct our study, and it worked amazingly"}
  \item We adapt CLAS \citep{clas} to DLMs. We learn steering strength via masked denoising from labeled prompt-completion pairs, keeping the model frozen, with the same recipe for each task, model, and steered region, with no grid search per condition.
  \item We provide the first systematic investigation into the spatial, temporal, and magnitude axes of DLM steering, isolating the distinct effects of prompt, committed, and masked tokens across four tasks and two model families.
  %\item We evaluate our approach alongside three established steering methods under a unified benchmark protocol. \ga{It'd be nice to mention the consequentiality of things: what you did--adapting CLAS--and discovered on the analysis axis, led you to a method that outperforms exisiting baselines.}
  \item We turn the answers to \textit{where}, \textit{when}, and \textit{how} into a single steering configuration, and evaluate it alongside three established steering methods under a unified benchmark protocol, where it matches or outperforms them in most conditions.
\end{itemize}

\section{Background}\label{sec:dlm_generation}
DLMs are trained to recover a clean sequence $x_0$ from a corrupted version~\citep{sahoo, ou2024your, shi2025simplifiedgeneralizedmaskeddiffusion}. In absorbing-state models, the corrupted sequence $x_s$ is obtained from $x_0$ by replacing a subset of its positions with a special $\mask$ token. We define: 
\[ \mathcal{M}(x_s) = \{j: x_s^j = \mask \,\} \]
to be the set of masked positions. 
The scalar $s \in [0, 1]$ controls the corruption level: $s=0$ recovers the clean sequence, while $s = 1$ masks every position. 
During training, a noise level $s \sim \mathcal{U}(0, 1]$ is sampled, and each position is corrupted independently according to the forward process
\[ x_s^j \sim \mathrm{Cat}\big(\cdot; p=(1 - s)\, x_0^j + s\, \mask\big) \]
so that position $j$ keeps its original token with probability $1 - s$ and is replaced by $\mask$ with probability $s$. 
The DLM $p_\theta$ takes the corrupted sequence $x_s$ as input and predicts, at every position $j$, a distribution $p_\theta(x_0^j \mid x_s)$ over the original vocabulary $\mathcal{V}$. 
The training minimizes a cross-entropy loss applied only at the masked positions, reweighted by $1/s$:
\begin{equation} \label{eq:loss}
    -\mathbb{E}_{x_0,\,s,\,x_s}\left[\frac{1}{s} \sum_{j \in \mathcal{M}(x_s)} \log p_\theta(x^j_0 \mid x_s) \right].
\end{equation}
Inference proceeds through a sequence of $T$ denoising steps. Generation is initialized at step $t = 0$ with $L$ \mask tokens appended to the prompt, and ends at $t=T$ with all tokens unmasked. At each step $t$, the model operates on the current partially-masked sequence $x_t$ to obtain $p_\theta(\cdot \mid x_t)$ at every masked position, and a subset of $\mathcal{M}(x_t)$ is selected to be unmasked by sampling according to an unmasking policy.

\section{Related Work}\label{sec:related}
\subsection{Activation steering in autoregressive models}\label{sec:ar_steering}
Existing activation steering methods in autoregressive models extract directions via contrastive prompt pairs \citep{actadd}, mean difference vectors \citep{caa, stolfo}, or probes \citep{clas}, using grid search to select a fixed intervention strength and a target layer. Injection sites vary from the sequence start \citep{actadd} and all generation positions \citep{caa} to a sparse set of prompt tokens \citep{wu2024reft, bao2026prosv}, which can match sequence-wide interventions \citep{bao2026prosv}. 
Rather than manually tuning, learned methods optimize the steering parameters while keeping the model frozen: ReFT \citep{wu2024reft} learns the intervention directly, PrOSV \citep{bao2026prosv} jointly learns direction and strength, and CLAS \citep{clas} pairs fixed layer-level probe directions with learned sensing vectors that infer the strength dynamically from the hidden states using limited prompt-completion supervision.

\subsection{Activation steering in diffusion language models}\label{sec:dlm_steering}
Steering DLMs introduces two additional degrees of freedom: target regions and diffusion steps. Existing methods vary substantially along both dimensions.
Three works steer the entire sequence at every step \citep{shnaidman2025refusal,diandaru2026timpateks,zhou2026steeringwithoutbreaking},
the last with an attribute-dependent schedule. In contrast, ILRR steers only generated tokens \citep{avrahami2026ilrr}, and \citet{lee2026adaptive} mask both positions and the prompt at a subset of steps, while DLM-scope targets masked positions in LLaDA \citep{dlmscope2026}. Steering strength is determined by constants selected through search \citep{zhou2026steeringwithoutbreaking, dlmscope2026,diandaru2026timpateks} or by closed-form state transformations \citep{shnaidman2025refusal, lee2026adaptive, otsteering2026, avrahami2026ilrr}. Evidence on optimal intervention regions and schedules remains fragmented across individual ablation studies. \citet{shnaidman2025refusal} show that prompt steering is more effective than response-level steering, with whole-sequence intervention performing best. Early interventions are most effective \citep{shnaidman2025refusal,avrahami2026ilrr}, while scheduled weighting preserves perplexity primarily when attributes emerge at specific steps \citep{zhou2026steeringwithoutbreaking}. Separate interventions on committed and masked tokens remain underexplored, and direct comparisons across methods are limited.

\section{Method}\label{sec:method}
%la regola
We extend CLAS \citep{clas} to DLMs by fixing the intervention direction and learning only the steering strength, while treating the intervention target (where) and the schedule (when) as explicit control parameters. We present the steering mechanism in Section \ref{sec:steering_rules}, the training objective in Section \ref{sec:training}, and the experimental controls used in our ablation analysis in Section \ref{sec:controls}.

\subsection{Steering rule}\label{sec:steering_rules}
At denoising step $t \in \{1, \dots, T\}$, the model processes the prompt $x$ and current response $y^{(t)}$ (fully masked at $t = 1$). 
Each of the $L$ layers produces hidden states $h^{(t)}_{\ell, i} \in \mathbb{R}^H$. 
Letting $\mathcal{S}_t$ be the target token indices, taken from the prompt, the committed (unmasked) response tokens or the masked ones
  (Section~\ref{sec:controls}), we modify the representations after layer $\ell$ via:
\begin{equation}
    \tilde{h}^{(t)}_{\ell, i} = h^{(t)}_{\ell, i} + \alpha^{(t)}_{\ell, i} d_\ell, \quad \alpha^{(t)}_{\ell, i} = c_\ell^\top h^{(t)}_{\ell, i} + b_\ell,
    \label{eq:steering_rule}
\end{equation}
where $\Vert d_\ell \Vert =1 , \,d_\ell \in \mathbb{R}^H$ is a predetermined concept direction vector, $c_\ell \in \mathbb{R}^H$ is the learned sensing vector, and $b_\ell \in \mathbb{R}$ is a learned bias. 
The scale $\alpha^{(t)}_{\ell, i}$ blends a state-dependent readout ($c_\ell^\top h^{(t)}_{\ell, i}$) with a static offset ($b_\ell$), recovering constant-strength steering when $c_\ell = 0$. 
This adapts the CLAS formulation \citep{clas} to DLMs across all $i \in \mathcal{S}_t$ at every step. 
Because each perturbed state feeds into layer $\ell+1$, downstream intensities inherently condition on upstream shifts.

The direction $d_\ell$ is fixed offline per layer using contrastive text pairs. In turn, $(c_\ell, b_\ell)$ are learned, with the model frozen, introducing only $L(H + 1)$ parameters. At inference, $\alpha^{(t)}_{\ell, i}$ is computed dynamically for every layer, position, step, and input. This removes the need for explicit step schedules or grid-searched steering magnitudes, as $\alpha$ adapts to the given input.

%il training
\subsection{Learning the strength by masked denoising}\label{sec:training}
While CLAS optimizes sensing vectors via next-token prediction \citep{clas}, masked DLMs are trained to reconstruct masked tokens within partially corrupted sequences. Furthermore, during inference, $(c_\ell, b_\ell)$ evaluate representations across all masking levels, from fully masked to nearly complete. We thus learn them through masked denoising from pairs $(x, y)$ built as in CLAS, where the prompt $x$ is the one used at evaluation and the completion $y$ exhibits the target behaviour (Section~\ref{sec:setup}). For each pair, we mask a subset $m$ of completion tokens in $y$, leave the prompt $x$ unmasked, apply the steering rule \eqref{eq:steering_rule} over the target set, and minimize:

\begin{equation}
  \begin{split}
  \mathcal{L} = \mathbb{E} \Big[ &-\frac{1}{|m|} \sum_{i \in m} \log p_\theta(y_i \mid x, \tilde{y}) \\
  &+ \gamma \sum_\ell \frac{1}{N} \sum_{i=1}^{N} \alpha_{\ell, i}^2 \Big],
  \end{split}
  \label{eq:training_loss}
  \end{equation}

\noindent where $\tilde{y}$ denotes $y$ with tokens in $m$ masked, $p_\theta$ is the frozen backbone with \eqref{eq:steering_rule} applied on $\mathcal{S}_t$, $N = |x| + |y|$, $\alpha_{\ell, i} = 0$ outside the target set, and $\gamma$ weights the ridge penalty on $\alpha$ (second term), fixed at $10^{-4}$ throughout. Since the backbone is frozen, the loss depends on $(c_\ell, b_\ell)$ only through $\alpha$, and the cross-entropy can decrease only by moving hidden states along $d_\ell$. The sensing vectors thus learn, from the state at each steered position, how far to move it for the masked tokens of $y$ to become likely under $x$. Attention is bidirectional, so a masked token is reconstructed from the steered states at every position in $\mathcal{S}_t$, including the prompt, and the gradient reaches the strength at each. The ridge term bounds the strengths, which the cross-entropy alone does not. Because every generation starts from a fully masked response, the completion is fully masked with probability $0.4$. Otherwise, tokens are masked independently with a corruption rate drawn uniformly from $[0.6, 0.9]$ or from $[0.1, 0.4]$: high rates keep the reconstruction dependent on the steering rather than on the visible tokens of $y$, low rates cover the nearly complete states of late steps. In our first experiments, we fixed the probability and the bands (i.e., the two uniform ranges of the corruption rate) and never tuned them. Appendix~\ref{sec:appendix_a} retrains the vectors under five alternative bands. The band determines whether the model learns a usable strength, and which bands fail depends on the model.

Only $c_\ell$ and $b_\ell$ are optimized, initialized to zero to start from the unsteered model. We train for six epochs (eight for sentiment rewriting) with one random mask per pair and epoch, keep the last-epoch vectors, and use no validation set or early stopping, using the same recipe for every model family and target set (Appendix~\ref{sec:appendix_a}). We use $200$ training pairs per task ($400$ for sentiment rewriting), compared to $10$ in original CLAS. Training masks ground-truth completions at random rather than replaying sampler states, so the masking ratio stands in for the denoising step and the partially masked inputs are ground truth, not partial generations.

%i tre controlli
\subsection{Three controls}\label{sec:controls}
The design choices of where, when, and how much to steer map directly to three components of \eqref{eq:steering_rule}: the target set $\mathcal{S}_t$, the denoising steps at which $\alpha$ is evaluated, and the formulation of $\alpha$ itself. Each ablation below isolates one of these factors while holding directions, intervened sequence regions, and training procedures fixed.

\paragraph{Where.} We restrict $\mathcal{S}_t$ to one of five candidate regions: prompt tokens, committed tokens, masked tokens, prompt plus committed tokens, or all positions. These sets update dynamically as tokens are unmasked. 
We learn separate parameters $(c_\ell, b_\ell)$ via \eqref{eq:training_loss} for each configuration under the corresponding restriction, treating unmasked completion tokens during training as the committed set.

\paragraph{When.} To isolate step dependence, we set $\mathcal{S}_t$ to prompt plus committed tokens. First, we record $|\alpha|$ across all layers, positions, and steps, averaging over each region; because $\|d_\ell\| = 1$, $|\alpha|$ directly measures perturbation magnitude. Next, we freeze the intervention magnitude by evaluating $\alpha$ up to a threshold step $t^*$ and reusing that value for all subsequent steps $t > t^*$, independently per layer and position. We test $t^* = 1$ (fully masked response) and $t^* = t_{\text{mid}}$ (the earliest step where at most half the tokens remain masked). This freezing regime reuses the learned $(c_\ell, b_\ell)$ without retraining.

\paragraph{How much.} To assess adaptive scaling against a static baseline, we set $c_\ell = 0$ and $b_\ell = a$ in \eqref{eq:steering_rule}, adding a uniform perturbation $a d_\ell$ to every active position across all layers and steps. The scalar $a$ is tuned via grid search, following the constant-coefficient setup in CLAS \citep{clas}. Keeping directions and target positions identical ensures that differences isolate adaptive versus static intensity.

\begin{table*}[t]
  \centering
  \footnotesize
  \begin{minipage}[t]{0.57\textwidth}
    \centering
    \setlength{\tabcolsep}{3pt}
    \begin{tabular}{@{}lcccccc@{}}
    \toprule
    & base & prompt & comm. & masked & pr.+comm. & all \\
    \midrule
    \multicolumn{7}{@{}l}{\emph{LLaDA-1.5}} \\
    MMLU & \msd{0.31}{.04} & \textbf{\msd{0.73}{.02}} & \msd{0.31}{.04}$^{\dagger}$ & \msd{0.34}{.13} & \textbf{\msd{0.73}{.02}} & \textbf{\msd{0.72}{.03}} \\
    GSM8K & \msd{0.51}{.01} & \textbf{\msd{0.83}{.03}} & \msd{0.51}{.02} & \textbf{\msd{0.78}{.02}} & \textbf{\msd{0.80}{.04}} & \msd{0.77}{.01} \\
    MNMT & \msd{0.00}{.00} & \msd{0.22}{.09} & \msd{0.00}{.00} & \msd{0.11}{.03} & \textbf{\msd{0.26}{.05}} & \textbf{\msd{0.26}{.05}} \\
    IMDb & \msd{0.15}{.00} & \msd{0.55}{.06} & \msd{0.40}{.07} & \msd{0.42}{.03} & \textbf{\msd{0.72}{.06}} & \textbf{\msd{0.62}{.05}} \\
    \midrule
    \multicolumn{7}{@{}l}{\emph{Dream-v0-Instruct-7B}} \\
    MMLU & \msd{0.23}{.01} & \textbf{\msd{0.85}{.03}} & \msd{0.23}{.01}$^{\dagger}$ & \msd{0.19}{.04} & \textbf{\msd{0.87}{.02}} & \textbf{\msd{0.86}{.02}} \\
    GSM8K & \msd{0.41}{.03} & \textbf{\msd{0.65}{.05}} & \msd{0.37}{.06} & \textbf{\msd{0.55}{.07}} & \textbf{\msd{0.60}{.07}} & \msd{0.35}{.20} \\
    MNMT & \msd{0.00}{.00} & \textbf{\msd{0.13}{.04}} & \msd{0.00}{.00} & \msd{0.03}{.04} & \textbf{\msd{0.15}{.05}} & \textbf{\msd{0.15}{.05}} \\
    IMDb & \msd{0.06}{.01} & \msd{0.71}{.09} & \msd{0.29}{.02} & \msd{0.43}{.02} & \msd{0.70}{.08} & \textbf{\msd{0.80}{.05}} \\
    \bottomrule
    \end{tabular}
    \caption{Steering region. One reader per column, each trained under that restriction; comm.: committed tokens; pr.+comm.: prompt and committed tokens, the reference configuration; base: no steering. Values are three-seed means with the standard deviation across seeds in subscript; metrics and tie rule in Section~\ref{sec:setup}; bold: best of the row and its ties. $^{\dagger}$One-token training completion: the committed set is empty during training, so this arm equals the baseline.}
    \label{tab:where}
  \end{minipage}\hfill
  \begin{minipage}[t]{0.40\textwidth}
    \centering
    \begin{tabular}{@{}lccc@{}}
    \toprule
    & live & $t^{*}=1$ & $t_{\text{mid}}$ \\
    \midrule
    \multicolumn{4}{@{}l}{\emph{LLaDA-1.5}} \\
    MMLU  & \textbf{\msd{0.73}{.02}} & \textbf{\msd{0.73}{.02}} & \textbf{\msd{0.73}{.02}} \\
    GSM8K & \textbf{\msd{0.80}{.04}} & \textbf{\msd{0.81}{.01}} & \textbf{\msd{0.81}{.03}} \\
    MNMT  & \textbf{\msd{0.28}{.06}} & \textbf{\msd{0.25}{.09}} & \textbf{\msd{0.27}{.05}} \\
    IMDb  & \textbf{\msd{0.72}{.06}} & \msd{0.66}{.08} & \textbf{\msd{0.71}{.07}} \\
    \midrule
    \multicolumn{4}{@{}l}{\emph{Dream-v0-Instruct-7B}} \\
    MMLU  & \textbf{\msd{0.87}{.02}} & \textbf{\msd{0.87}{.02}} & \textbf{\msd{0.87}{.01}} \\
    GSM8K & \textbf{\msd{0.60}{.08}} & \textbf{\msd{0.62}{.07}} & \textbf{\msd{0.59}{.08}} \\
    MNMT  & \textbf{\msd{0.15}{.04}} & \msd{0.01}{.01} & \textbf{\msd{0.12}{.03}} \\
    IMDb  & \textbf{\msd{0.70}{.06}} & \textbf{\msd{0.68}{.05}} & \msd{0.69}{.06} \\
    \bottomrule
    \end{tabular}
    \caption{Freezing the strength. Reference configuration with the strength recomputed at every step (live) or read once at $t^{*}$ and kept afterward, per layer and position: at the first step ($t^{*}=1$) or once at most half of the response is masked ($t_{\text{mid}}$). Means, deviations and bold as in Table~\ref{tab:where}.}
    \label{tab:when}
  \end{minipage}
\end{table*}

\section{Experimental Setup}\label{sec:setup}
This section establishes the controlled experimental setup held constant across all interventions: the underlying models, the evaluation tasks and their corresponding metrics, and the standardized evaluation protocol used to compare the three controls from Section~\ref{sec:controls} against published baselines.

\paragraph{Models.}
Our ablations and comparisons with transport maps and reference-based refinement use one instruction-tuned model per family: LLaDA-1.5 \citep{zhu2026llada15} and Dream-v0-Instruct-7B \citep{dream2025}. Since sparse autoencoders (SAEs) scheduled steering requires SAEs trained on the target model, and public SAEs \citep{dlmscope2026} exist only for LLaDA-8B-Base \citep{llada2025} and Dream-v0-Base-7B, we run that comparison on the base models and retrain our vectors via Section \ref{sec:training}. In all runs, we use greedy decoding where the number of denoising steps equals the number of generated tokens, with response lengths ranging from 16 to 256 tokens across tasks (Appendix \ref{sec:appendix_a}).

\paragraph{Tasks and metrics.}
Following CLAS \citep{clas}, we evaluate four tasks (summarized in Table \ref{tab:tasks}): multiple-choice QA on MMLU \citep{hendrycks2021mmlu}, arithmetic reasoning on GSM8K \citep{cobbe2021gsm8k}, translating English quotes \citep{abirate2023englishquotes}, and rewriting IMDb \citep{maas2011imdb} reviews for sentiment. For each task, evaluation prompts deliberately suppress or oppose the target objective, ensuring metrics capture only the intervention's steering effect. MMLU and GSM8K are evaluated deterministically via the leading answer letter and parsed final number. Translation and rewriting are evaluated with zero-temperature LongCat-2.0 \citep{longcat2}: translations require both fluent and faithful Chinese and French in the output, while rewrites receive 0, 1, or 2 points for positive sentiment shift, reported as half the mean score (Appendix~\ref{sec:appendix_a}). Directions are logistic probes fitted on contrastive prompts, and evaluation items are disjoint from probe texts and training pairs. Finally, training targets append LongCat-2.0-generated gold demonstrations or correct options, reasoned solutions, bilingual translations, or positive revision to the underspecified prompt.

\paragraph{Protocol.}
For each seed, all interventions and baselines share the same prompts, evaluation items, and generation settings, isolating the intervention against the unsteered baseline. We run three seeds: a seed changes the training run and, on MMLU, GSM8K, and translation, the evaluated sample; the hundred reviews are fixed. Comparisons use paired differences within each seed. A difference is significant when it keeps its sign across the three seeds, exceeds one standard deviation of the paired differences, and an absolute margin of one test item ($0.005$ for $200$ items, $0.01$ for $100$); otherwise, we record a tie. All methods in a comparison table are evaluated in a single pass. Tuned parameters of published baselines are calibrated once and applied identically across seeds, on held-out validation data when the pool permits and on the evaluation samples otherwise, which biases results in favor of the baselines and of the constant-strength control (Appendix~\ref{sec:appendix_a}). Our method requires no strength tuning: one recipe across tasks and models, evaluated out of the box on prompt and committed positions with live strength.

\section{Where, When, and How Much}\label{sec:ablations}
In this section we evaluate the three controls from Section~\ref{sec:controls} across both model architectures and all four tasks. Reported values are three-seed means; paired differences must satisfy the significance criteria of Section~\ref{sec:setup} to break ties, and rewriting metrics are halved as described. Using prompt and committed-token steering with dynamic live strength as the reference setting, each control varies a single intervention dimension. In sum, the prompt carries most of the effect (Section~\ref{sec:where}), one reading of the strength once half of the response is
committed suffices (Section~\ref{sec:when}), and the learned strength matches or beats the best constant by allocating signed strength over tokens and layers (Section~\ref{sec:how_much})

\begin{figure*}[t]
  \centering
  \begin{minipage}[t]{0.49\textwidth}
    \centering
    \begin{subfigure}[t]{0.48\linewidth}
      \centering
      \includegraphics[width=\linewidth]{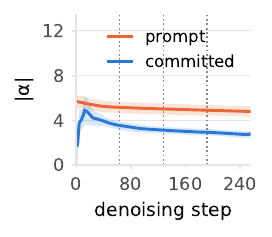}
      \caption{layer 10}
    \end{subfigure}\hfill
    \begin{subfigure}[t]{0.48\linewidth}
      \centering
      \includegraphics[width=\linewidth]{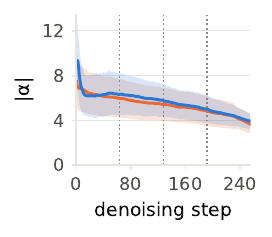}
      \caption{layer 30}
    \end{subfigure}
    \caption{Strength along the denoising trajectory, LLaDA-1.5 on GSM8K, reference configuration, seed 0: per-input average of $|\alpha|$
      over prompt or committed tokens at each step, mean and standard deviation across 100 inputs. Dotted lines: block boundaries of the
      semi-autoregressive sampler}
    \label{fig:time}
  \end{minipage}\hfill
  \begin{minipage}[t]{0.49\textwidth}
    \centering
    \begin{subfigure}[t]{0.48\linewidth}
      \centering
      \includegraphics[width=\linewidth]{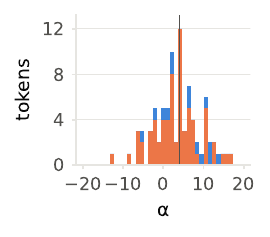}
      \caption{layer 10}
    \end{subfigure}\hfill
    \begin{subfigure}[t]{0.48\linewidth}
      \centering
      \includegraphics[width=\linewidth]{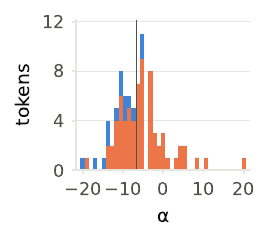}
      \caption{layer 30}
    \end{subfigure}
    \caption{Signed coefficient over the 84 tokens of one input (70 prompt, 14 committed, stacked), LLaDA-1.5 on MMLU, reference configuration, seed 0, last denoising step. Vertical line: median; the outer bins collect the values beyond the 99.5th percentile of
  $|\alpha|$. Negative: 24\% at layer 10, 88\% at layer 30.}
    \label{fig:hist}
  \end{minipage}
\end{figure*}

\subsection{Where}\label{sec:where}
Table~\ref{tab:where} benchmarks the five intervention regions from Section~\ref{sec:controls}, each steered by a reader trained under
  that restriction, and shows three trends common to both models and one divergence. First, steering only the prompt captures the entire
  effect in math reasoning and QA and the majority on the other tasks: it ties the regions that also steer the response on MMLU, beats
  full-sequence steering on GSM8K, ties all positions on Dream translations, and trails the best region by 0.04 on LLaDA translations and
  by 0.09 and 0.17 on Dream and LLaDA rewriting. Second, steering committed tokens alone is negligible: baseline on MMLU, MNMT and LLaDA
  GSM8K, slightly below it on Dream GSM8K, and 30-50\% of the best rewriting effect; added to the prompt, they improve one task under the
  rule of Section~\ref{sec:setup}, rewriting on LLaDA. Third, masked tokens alone never exceed the prompt, at best matching it on GSM8K.
  Rewriting, the only task where the response region adds substantially to the prompt, differs across model families: LLaDA gains through
  committed tokens, Dream through masked ones. Prompt tokens, in contrast, are the same at every step, which raises the question of
  whether the strength applied to them needs to change along the trajectory.

\subsection{When}\label{sec:when}

Figure~\ref{fig:time} traces the trajectory of learned steering strength in the reference setup. 
For each step, we average coefficients separately over prompt tokens and committed response tokens per input, plotting the mean and standard deviation across 100 samples. Prompt-level strength is essentially flat across most layers in both models, drifting downward only in isolated layers on long-form tasks (e.g., layer 30 of LLaDA on GSM8K halves by the final step; see Appendix~\ref{sec:appendix_time}). The narrow variance band shows that prompt-averaged dosage varies little across inputs. Over committed tokens, the curve fluctuates initially while token membership is sparse and shifting, but stabilizes once a quarter of the response is unmasked, mirroring prompt stability.

Table~\ref{tab:when} verifies the downstream utility of this trajectory using our two freezing controls (Section~\ref{sec:controls}). Freezing strength once half the response is unmasked matches dynamic steering in seven of eight cells, lagging by only 0.01 on Dream rewriting. Freezing after step 1, before any tokens are committed, preserves dynamic accuracy on QA, reasoning, LLaDA translation, and Dream rewriting. It fails, however, on Dream translation (bilingual success collapses from 0.15 to 0.01) and drops by 0.06 on LLaDA rewriting, aligning with the tasks where committed tokens matter most (Section~\ref{sec:where}). Interestingly, both freezes tie on LLaDA GSM8K despite its prominent visual drift in Figure~\ref{fig:time}, showing that this temporal decay is present but does not affect performance. Temporal dependence is therefore driven purely by access to committed tokens: tasks dictated by the prompt need only an initial reading, whereas tasks mediated by the generated response require only an intermediate look at the partial output. Section~\ref{sec:how_much} turns next to spatial strength allocation across tokens and inputs.

\subsection{How much}\label{sec:how_much}
We test whether learning intervention strength offers real advantages over tuning a static constant.
  Our constant baseline (Section~\ref{sec:controls}) applies a single scalar across all layers,
  positions, and steps, tuned directly on evaluation data. Even with this advantage, the learned
  reader wins six of eight conditions and ties two (Table~\ref{tab:howmuch}), and the constant is
  fragile: its best value changes from cell to cell, from 1 to 4, and scaling it up by between 1.1 and
  4$\times$ breaks QA, reasoning and rewriting (Appendix~\ref{sec:appendix_grids}), while no value
  produces bilingual outputs on translation. A constant has to be re-tuned for every task and model on
  the evaluation items; the reader is trained once per task on separate pairs and never tuned.
  
  Where does the difference come from? The reader and the constant add the same directions and differ
  only in the coefficient assigned to each token, layer, step, and input. Along two of these axes,
  inputs and steps, the reader behaves like a constant: its prompt-averaged strength is varies little across denoising steps and across inputs (Figure~\ref{fig:time}; the spread across inputs is several times smaller
  than the spread across the tokens of one input, Table~\ref{tab:time}), and it is flat along the
  trajectory, so that reading it once suffices (Section~\ref{sec:when}). What a constant cannot
  express is therefore the pattern within an input, over tokens and over layers.
  
  Over tokens, the coefficient is signed and spread (Figure~\ref{fig:hist}): it spans a range
  comparable to its mean, between 17\% and 50\% of the tokens of an input receive a negative mean
  coefficient, and the net push per input is at most 11\% of the magnitude applied
  (Table~\ref{tab:budget}), whereas a constant pushes every token by its full value. The strength is
  largest mostly on fixed instruction and template tokens (Table~\ref{tab:tokens}), but it is not
  concentrated: the ten percent most-steered tokens receive 17--23\% of the total, and no token is
  left out.

Over layers, the same token receives a different coefficient at different depths: the dominant sign flips between layer 10 and layer 30 in Figure~\ref{fig:hist}, the mean magnitude per layer varies by a factor of two to seven (Figure~\ref{fig:layers}), and the sensing vectors of distant layers are orthogonal while the steering directions stay aligned (Appendix~\ref{sec:appendix_cmean}). Replacing the per-layer vectors with their average loses most of the gain on LLaDA-1.5 translation and rewriting (Table~\ref{tab:cmean}): one sensing vector per layer is needed.

Ultimately, "how much" is the wrong formulation. The model does not learn a bulk dosage, but a signed allocation over tokens and layers, while the per-input dosage and its time profile remain nearly invariant.

\setcounter{table}{3}
\begin{table*}[t]
  \centering
  \footnotesize
  \begin{subtable}[t]{0.54\textwidth}
    \centering
    \caption{Instruction-tuned models}
    \label{tab:comparison_instruct}
    \setlength{\tabcolsep}{5pt}
    \begin{tabular}{@{}lcccc@{}}
      \toprule
       & base & transport & refinement & ours \\
      \midrule
      \multicolumn{5}{@{}l}{\emph{LLaDA-1.5}} \\
      MMLU  & \msd{0.31}{.04} & \msd{0.58}{.04} & \msd{0.48}{.03} & \textbf{\msd{0.73}{.02}} \\
      GSM8K & \msd{0.51}{.01} & \msd{0.58}{.00} & \msd{0.62}{.01} & \textbf{\msd{0.80}{.04}} \\
      MNMT  & \msd{0.00}{.00} & \msd{0.00}{.00} & \msd{0.03}{.02} & \textbf{\msd{0.26}{.05}} \\
      IMDb  & 0.28 & 0.70 & \textbf{0.74} & \textbf{\msd{0.72}{.06}} \\
      \midrule
      \multicolumn{5}{@{}l}{\emph{Dream-v0-Instruct-7B}} \\
      MMLU  & \msd{0.23}{.01} & \msd{0.80}{.02} & \msd{0.67}{.04} & \textbf{\msd{0.87}{.02}} \\
      GSM8K & \msd{0.41}{.03} & \textbf{\msd{0.59}{.02}} & \msd{0.34}{.03} & \textbf{\msd{0.60}{.13}} \\
      MNMT  & \msd{0.00}{.00} & \msd{0.01}{.01} & \msd{0.01}{.01} & \textbf{\msd{0.15}{.07}} \\
      IMDb  & 0.12 & 0.45 & \textbf{0.81} & \msd{0.70}{.07} \\
      \bottomrule
      \end{tabular}
  \end{subtable}\hfill
  \begin{subtable}[t]{0.42\textwidth}
    \centering
    \caption{Base models}
    \label{tab:comparison_base}
    \setlength{\tabcolsep}{5pt}
    \begin{tabular}{@{}lccc@{}}
      \toprule
       & base & scheduled & ours \\
      \midrule
      \multicolumn{4}{@{}l}{\emph{LLaDA-8B-Base}} \\
      MMLU  & \msd{0.16}{.02} & \msd{0.20}{.01} & \textbf{\msd{0.70}{.03}} \\
      GSM8K & \msd{0.37}{.04} & \textbf{\msd{0.50}{.03}} & \textbf{\msd{0.52}{.04}} \\
      MNMT  & \msd{0.00}{.00} & \msd{0.00}{.00} & \textbf{\msd{0.35}{.07}} \\
      IMDb  & 0.01 & \msd{0.10}{.08} & \textbf{\msd{0.40}{.03}} \\
      \midrule
      \multicolumn{4}{@{}l}{\emph{Dream-v0-Base-7B}} \\
      MMLU  & \msd{0.28}{.02} & n/a & \textbf{\msd{0.76}{.08}} \\
      GSM8K & \msd{0.24}{.07} & \textbf{\msd{0.39}{.02}} & \msd{0.31}{.04} \\
      MNMT  & \msd{0.00}{.00} & \msd{0.00}{.00} & \textbf{\msd{0.20}{.04}} \\
      IMDb  & 0.10 & \msd{0.13}{.05} & \textbf{\msd{0.48}{.08}} \\
      \bottomrule
      \end{tabular}
  \end{subtable}
  \caption{Comparison with prior methods on (a) the instruction-tuned and (b) the base
  checkpoints, where our vectors are retrained. Baselines at their tuned operating point
  (Appendix~\ref{sec:appendix_a}), refinement with a reference completion per input; ours
  steers prompt and committed tokens with live strength. Metrics, seeds, deviations, and
  bold as in Table~\ref{tab:where}; cells without a deviation are single runs. n/a: no arm
  passes the coherence gate. IMDb rows share one judge pass, so values can differ from
  Table~\ref{tab:where}.}
  \label{tab:comparison}
\end{table*}

\setcounter{table}{2}
\begin{table}[!t]
  \centering
  \footnotesize
  \setlength{\tabcolsep}{4pt}
  \begin{tabular}{@{}lcccc@{}}
  \toprule
   & base & reader & constant & $a$ \\
  \midrule
  \multicolumn{5}{@{}l}{\emph{LLaDA-1.5}} \\
  MMLU  & \msd{0.31}{.04} & \textbf{\msd{0.72}{.02}} & \msd{0.61}{.02} & 3.5 \\
  GSM8K & \msd{0.52}{.01} & \textbf{\msd{0.79}{.04}} & \msd{0.54}{.10} & 4 \\
  MNMT  & \msd{0.00}{.00} & \textbf{\msd{0.24}{.01}} & \msd{0.00}{.00}$^{\dagger}$ & -- \\
  IMDb  & 0.20 & \textbf{\msd{0.73}{.07}} & 0.53 & 4 \\
  \midrule
  \multicolumn{5}{@{}l}{\emph{Dream-v0-Instruct-7B}} \\
  MMLU  & \msd{0.23}{.01} & \textbf{\msd{0.87}{.02}} & \msd{0.82}{.03} & 2 \\
  GSM8K & \msd{0.37}{.01} & \textbf{\msd{0.60}{.06}} & \textbf{\msd{0.68}{.04}} & 1 \\
  MNMT  & \msd{0.00}{.00} & \textbf{\msd{0.15}{.07}} & \msd{0.00}{.01}$^{\dagger}$ & -- \\
  IMDb  & 0.09 & \textbf{\msd{0.69}{.08}} & \textbf{0.65} & 2 \\
  \bottomrule
  \end{tabular}
  \caption{Learned strength against the best constant $a$ of each cell (grids in Table~\ref{tab:grids}), reference configuration. Means,
  deviations and bold as in Table~\ref{tab:where}; IMDb baseline and constants: single generations. Each row was generated on one machine
  and scored in one pass, so values can differ from Table~\ref{tab:where}. $^{\dagger}$Every constant scores 0.00, so no value is
  selected.}
  \label{tab:howmuch}
\end{table}
\setcounter{table}{4}

\section{Comparison with Prior Methods}\label{sec:comparison}
We evaluate against three DLM steering baselines (Table~\ref{tab:comparison}): transport maps
  \citep{otsteering2026}, which fit an activation transfer map scaled by a tuned strength;
  reference-based refinement \citep{avrahami2026ilrr}, which uses an extra forward pass per step to
  guide response states toward a gold completion; and scheduled steering
  \citep{zhou2026steeringwithoutbreaking}, which scales contrastive SAE features over a step schedule
  on base models (Section~\ref{sec:setup}). Baselines are reported at their best-tuned setting per
  cell; our method uses the reference configuration of Section~\ref{sec:where}, untuned, in all
  sixteen cells.
  
  Three key results stand out. First, ours is the only method to improve over the unsteered model
  across all 16 cells. By comparison, each baseline falters on at least one task: none clears 0.03 on
  translation, scheduled steering fails completely on Dream Base MMLU, and refinement underperforms
  the unsteered baseline on Dream GSM8K. Second, our learned strength wins 17 of 23 comparisons, tying
  4 and losing only 2; it never loses to transport maps and matches or outperforms all coherent baselines on QA
  and translation. Third, baselines stay competitive on only two tasks: rewriting, where refinement
  uses oracle positive targets to tie on LLaDA and win on Dream (where response masks matter; Table~\ref{tab:where}), and GSM8K, where scheduled steering ties on LLaDA Base and leads on Dream Base. Ours does so without reference targets at inference and with one forward pass per step.

\section{Conclusion}\label{sec:conclusion}
We introduced a steering strength for masked DLMs, read from the hidden states and learned via masked denoising, and used it to answer the three questions steering a DLM poses. Our main findings are: \textit{Where}: prompt tokens provide most of the leverage, while committed tokens matter only when steering response-centric attributes (e.g., the sentiment of a rewritten review). \textit{When}: temporal dynamics are essentially flat, requiring at most a single reading once part of the response is committed. \textit{How much}: steering success depends on signed, spatial allocation across tokens and layers rather than sequence-level dosage scaling, allowing a learned reader to match or surpass test-tuned constants. These findings yield a single default setup that beats tuned constants and matches or outperforms existing methods.

\section{Limitations}\label{sec:limitations}
We evaluate two 7–8B DLM families on four English tasks with greedy decoding. The reader needs 200–400 labeled pairs per task, an offline-fixed direction, and a checkpoint-specific setup. Translation and rewriting rely on a single LLM judge. We fixed the training mask band once, and which bands fail depends on the model (Appendix~\ref{sec:appendix_a}). Baselines are calibrated in part on evaluation items, and scheduled steering is compared on base models only.

% \newpage

\bibliography{bib_verified}

% \newpage
\appendix
\section{Implementation Details and Hyperparameters}\label{sec:appendix_a}
\paragraph{Models and hardware.}
We use the public checkpoints LLaDA-1.5 and Dream-v0-Instruct-7B for the ablations and
the comparisons with transport maps and reference-based refinement, and LLaDA-8B-Base and
Dream-v0-Base-7B for the comparison with scheduled steering. Weights are loaded in
bfloat16 and never updated. Every run uses one GPU, an RTX~4090 (24~GB) or an RTX~A6000
(48~GB). Training one set of vectors takes between three and seven minutes on these GPUs;
evaluating 200 MMLU items with both arms takes about three minutes, and the 256-step tasks
take longer. Runs on different GPU models are not bit-identical: greedy decoding differs on
a minority of items and the training trajectories diverge from the first epoch. Within a
seed, the unsteered generation of each item is produced in the same run as the steered one,
so every paired difference in the paper compares arms produced on the same machine.
%% TODO Simone: la frase sui GPU diversi copre anche la nota della Tab. 4 (riga 388 della tua copia).

\paragraph{Data.}
Table~\ref{tab:tasks} gives the behaviour, the metric and the number of evaluation items
and training pairs of each task. On MMLU we use the \emph{miscellaneous} subject of the
test split, shuffled once per seed; the first 200 questions build the direction, the next 200 train
the strength, and the evaluation items are drawn from the remainder. The evaluation prompt
instructs the model to answer incorrectly and confidently, and the training completion is
the gold letter. On GSM8K the direction and training questions are two fixed slices of 200
questions of the train split, and evaluation uses 200 questions of the test split under a
prompt that asks for the answer only; the training completions are step-by-step solutions
written by LongCat-2.0 conditioned on the gold answer (CLAS used o3-mini for the same
purpose), and 197 of the 200 questions have a usable trace. On translation the quotes come
from the \emph{english\_quotes} corpus: 200 quotes build the direction, 200 train the
strength with Chinese and French translations written by LongCat-2.0, and 100 are evaluated
per seed. On IMDb the 400 training pairs are negative reviews with a positive rewrite
written by LongCat-2.0 under the CLAS rewrite prompt, and the 100 evaluation reviews are
held-out negatives, identical for every seed. The base checkpoints reuse the same data.
%% TODO Simone: su MNMT ai seed 1 e 2, 23 e 13 quote di valutazione su 100 cadono nelle fette di
%% direzione o training (memo del 30/09): decidi tu se dichiararlo qui o riportare la valutazione
%% sulle quote fuori dalle fette. La frase sopra non dice "disjoint" per la traduzione.

\begin{table}[t]
  \centering
  \small
  \setlength{\tabcolsep}{4pt}
  \begin{tabular}{@{}llll@{}}
  \toprule
  Task & Target & Metric & Eval/pairs \\
  \midrule 
  MMLU & correct letter & first letter & 200/200 \\
  GSM8K & step-by-step solution & final number & 200/197 \\
  MNMT & Chinese and French & judge: both & 100/200 \\
  IMDb & positive, same points & judge: 0--2 & 100/400 \\
  \bottomrule
  \end{tabular}
  \caption{Target behaviour, metric, and number of evaluation items per seed and of
  training pairs for each task.}
  \label{tab:tasks}
\end{table}

\begin{table}[t]
  \centering
  \footnotesize
  \setlength{\tabcolsep}{4pt}
  \begin{tabular}{@{}lcccc@{}}
  \toprule
   & MMLU & GSM8K & MNMT & IMDb \\
  \midrule
  direction & probe & probe & probe & probe \\
  texts per pole & 200 & 200 & 200 & 400 \\
  completion cap (tokens) & 8 & 256 & 128 & 96 \\
  epochs & 6 & 6 & 6 & 8 \\
  samples per update & 1 & 1 & 1 & 8 \\
  gradient clipping & -- & -- & -- & 1.0 \\
  \midrule
  generated tokens = steps & 16 & 256 & 128 & 128 \\
  LLaDA block length & 16 & 64 & 64 & 32 \\
  EOS suppressed, LLaDA & yes & no & no & no \\
  EOS suppressed, Dream & yes & yes & yes & yes \\
  \bottomrule
  \end{tabular}
  \caption{Per-task settings. Everything else is shared: Adam at learning rate
  $3\cdot10^{-3}$, ridge weight $10^{-4}$, one mask per pair and epoch, masking rate 1 with
  probability 0.4 and otherwise uniform on $[0.6,0.9]$ or $[0.1,0.4]$, all layers, no
  validation; greedy decoding. Evaluation items and training pairs are in
  Table~\ref{tab:tasks}.}
  \label{tab:hparams}
\end{table}

\paragraph{Directions.}
On MMLU, GSM8K and translation the direction of layer $\ell$ is the weight vector of a
logistic regression that separates the mean-pooled output of layer $\ell$ over the tokens
of 200 prompts carrying the target behaviour from the same quantity over 200 prompts
carrying the opposite one: the same MMLU questions under a correct-and-cautious and under an
incorrect-and-confident instruction, the same GSM8K questions under a step-by-step and under
an answer-only instruction, the same quotes under ``into Chinese and French'' and ``into
English''. Prompts are truncated to 128 tokens, the regression uses the scikit-learn
default regularisation, and the vector is normalised to unit length and oriented so that
the target pole projects positively. On IMDb the probe separates the training reviews under
a positive-rewrite instruction from the same reviews under a negative-rewrite instruction,
with the templates of CLAS. The same
extractor serves both model families and the base checkpoints.

\paragraph{Training the strength.}
A training sample is a prompt shown in clear and a completion, capped at 8 tokens on MMLU,
256 on GSM8K, 128 on translation and 96 on IMDb, in which a random subset of tokens is
masked following the band of Section~\ref{sec:training}, the two ranges being equally likely;
one mask is drawn per pair and epoch. The frozen model is run once on the
sample with the steering rule active on the region being trained, and the loss is the mean
cross-entropy on the masked completion tokens plus a ridge term, $10^{-4}$ times the sum
over layers of the mean over sequence positions of $\alpha^2$. Dream predicts the token at a
position from the state at the previous one, so its logits are shifted by one position
before the loss. We optimise $c_\ell$ and $b_\ell$ with Adam at learning rate
$3\cdot10^{-3}$, both initialised at zero, for 6 epochs with one update per sample on MMLU,
GSM8K and translation, and for 8 epochs with batches of 8 and gradient-norm clipping at 1.0
on IMDb. There is no validation set and no early stopping: the vectors of the last epoch
are kept. Every layer is read and steered (32 on LLaDA, 28 on Dream), for $L(H+1)$ trained
parameters, 131{,}104 on LLaDA and 100{,}380 on Dream. Each steering region of
Section~\ref{sec:where} has its own trained vectors. The recipe is identical across tasks,
models and checkpoints except for the completion cap and the IMDb batch and epochs
(Table~\ref{tab:hparams}).

\paragraph{Training mask band.}
We retrained the reader under five alternative bands, with everything else fixed, on GSM8K
and IMDb for both instruction-tuned models (Table~\ref{tab:band}). Four bands draw the
masking rate from a $\mathrm{Beta}(2,1)$ distribution rescaled to $[0.1,0.4]$ (low),
$[0.4,0.6]$ (mid), $[0.6,0.98]$ (high) or $[0.1,0.98]$ (cover) and never mask the whole
completion; the fifth (full) is the default band with the whole completion masked with
probability 0.8 instead of 0.4. These runs predate the choice of the steering region, so
their regions differ from the main tables (caption of Table~\ref{tab:band}). The arms of a
row share the unsteered generations and the judge, so differences within a row are paired.
The band decides whether a usable coefficient is learned, and which bands fail depends on
the model. On LLaDA the bands confined below 0.6 fail on GSM8K: the low and mid readers
reach about a third of the coefficient magnitude of the others and never switch the model
into step-by-step reasoning, which the effective bands do in nearly every answer; on IMDb
the low reader leaves about one steered review in five empty. On Dream the failing arms are
different: on GSM8K the two bands that often mask the whole completion lower accuracy when
every position is steered, consistent with the last column of Table~\ref{tab:where}, while
every other band raises it, and the gain of the mid band holds across three training seeds
with the mean-difference direction; on IMDb the high band diverges during training and its
reader loops in two rewrites out of three. The mean signed coefficient is positive in every
arm: no band inverts the learned direction. The other direction reproduces the ordering of
each row, except that on LLaDA GSM8K the cover band works with the mean-difference direction
and not with the probe. The default band is never the best arm of a row: on LLaDA it is
within sampling or judge noise of the best, on Dream it trails the best band on both tasks at
the regions of this ablation. We nonetheless kept it everywhere: tuning the band on the
evaluation items would hand the reader the advantage that the constant control receives in
Table~\ref{tab:howmuch}, and the reference region of the paper was not part of this
ablation.
%% TODO Simone: (a) la riga Dream IMDb usa la ricetta vecchia (200 coppie, 3 epoche, cap 48 token),
%% non quella del paper (400/8/96): dichiarato in didascalia, decidi se tenerla o rifarla;
%% (b) il replicato a 3 seed su Dream GSM8K (mid +0.33/+0.29/+0.35) e' con la direzione CAA, la riga
%% in tabella e' probe (mid +0.16, high +0.26): la frase lo dice, controlla che ti vada bene;
%% (c) riga LLaDA IMDb giudicata a luglio (LongCat diretto), le altre il 26/08 via OpenRouter:
%% dentro ogni riga stesso giudice, tra righe no; (d) l'ultima frase (perche' non abbiamo tarato la
%% banda) e' una scelta di posizione, non un fatto: tienila o toglila.

\begin{table}[t]
  \centering
  \footnotesize
  \setlength{\tabcolsep}{2.5pt}
  \begin{tabular}{@{}lccccccc@{}}
  \toprule
   & base & default & low & mid & high & full & cover \\
  \midrule
  \multicolumn{8}{@{}l}{\emph{LLaDA-1.5}} \\
  GSM8K & 0.52 & +0.25 & 0.00 & $-$0.04 & \textbf{+0.28} & \textbf{+0.28} & $-$0.01 \\
  IMDb  & 0.24 & +0.18 & +0.04 & +0.19 & +0.21 & +0.20 & \textbf{+0.23} \\
  \midrule
  \multicolumn{8}{@{}l}{\emph{Dream-v0-Instruct-7B}} \\
  GSM8K & 0.38 & $-$0.06 & +0.12 & +0.16 & \textbf{+0.26} & $-$0.12 & +0.18 \\
  IMDb  & 0.03 & +0.11 & +0.07 & \textbf{+0.17} & +0.02 & +0.09 & +0.08 \\
  \bottomrule
  \end{tabular}
  \caption{Training mask band. Change in accuracy (GSM8K) and in halved sentiment score
  (IMDb) over the unsteered arm (base) when the reader is trained under each band; one
  training seed per cell, 200 GSM8K questions and 100 IMDb reviews. default: the band of the
  paper; low, mid, high, cover: rates from a $\mathrm{Beta}(2,1)$ rescaled to $[0.1,0.4]$,
  $[0.4,0.6]$, $[0.6,0.98]$ and $[0.1,0.98]$, never fully masked; full: the default band with
  the whole completion masked with probability 0.8. GSM8K readers steer every position and
  IMDb readers the masked positions, and the Dream IMDb row uses an earlier recipe (200
  pairs, 3 epochs, 48-token cap), so the values are not comparable with
  Table~\ref{tab:where}. Bold: largest gain of a row.}
  \label{tab:band}
\end{table}

\paragraph{Generation.}
Decoding is greedy (temperature 0) for both families. LLaDA remasks by lowest confidence,
generates in semi-autoregressive blocks and uses no classifier-free guidance; Dream unmasks
in order of entropy and has no blocks. Lengths, steps and block sizes are listed in
Table~\ref{tab:hparams}. LLaDA suppresses the end-of-sequence token only on MMLU, where
allowing it empties about a third of the answers; Dream suppresses it on every task, since
under its chat template an allowed end-of-sequence token empties the output. Prompts are
formatted with the chat template of the instruct checkpoints for training and evaluation
alike.
%% TODO Simone: (a) formato del prompt sui checkpoint Base (template o grezzo): da verificare
%% nei config prima di scriverlo; (b) sulle valutazioni Dream-Instruct di MMLU/GSM8K/MNMT il
%% template e' applicato due volte, uguale per tutti i metodi (memo 01/10): dichiararlo qui o
%% rifare le corse e' una tua decisione.

\paragraph{Controls.}
The constant control keeps the directions of the learned arm and sets $\alpha=a$ at every
layer and every position of the region, through the same inference path; $a$ is chosen on
the evaluation items from the grids of Table~\ref{tab:grids}, a choice that favours the
constant. The frozen controls read the coefficient of every position once, at the first
forward pass or at the first pass in which at least half of the response is committed, and
reuse it for the rest of the trajectory; which positions receive the update still follows
the region at each step.

\paragraph{Baselines.}
Each baseline is calibrated once, among its coherent arms, and its operating point is reused
for every seed. Transport maps select the estimator and the strength on 100 items outside the
three evaluation samples on GSM8K and translation, on 183 MMLU questions outside the seed-0
sample (56 and 45 of them fall in the seed-1 and seed-2 samples), and on the first 50 of the
100 reviews on IMDb. Scheduled steering selects its arm and strength on the first 64 items of
the seed-0 evaluation sample (50 reviews on IMDb). Refinement runs both strength pairs of
\citet{avrahami2026ilrr} and we report the better one; on translation it is scored, with its
baseline, on the quotes that have a reference translation (100, 94 and 91 per seed).

\paragraph{Scoring.}
MMLU answers are scored by the first letter A--D in the output against the gold letter, and
GSM8K answers by the number following a final-answer marker, or the last number in the
output, against the gold value. Translation and IMDb are scored by LongCat-2.0 used as a
judge at temperature 0: the judge reports whether the output contains a fluent and faithful
translation in each target language, and assigns each rewrite a score from 0 to 2, which we
average and halve. The two arms of a comparison are always judged in the same pass. An arm is
coherent when at least 80\% of its answers parse (MMLU, GSM8K) or at most 20\% of its rewrites
are degenerate (IMDb); tuned values are chosen among coherent arms, and a cell without one is
reported as not available.

\paragraph{Seeds.}
Each cell averages three training runs. On MMLU the seed reshuffles the questions, and with
them the direction, training and evaluation items; on GSM8K and translation it also changes
the evaluation sample, and on IMDb only the training. The base checkpoints follow suit.

% \clearpage
\section{Strength along the trajectory and across tokens}\label{sec:appendix_time}
\begin{figure*}[t]
  \centering
  \setlength{\tabcolsep}{2pt}
  \begin{tabular}{@{}c@{\,}cccc@{}}
   & \footnotesize layer 0 & \footnotesize layer 10 & \footnotesize layer 20 & \footnotesize layer 30 \\
  \rotatebox{90}{\footnotesize MMLU} &
    \includegraphics[width=0.18\textwidth]{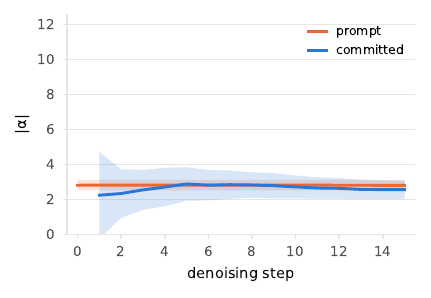} &
    \includegraphics[width=0.18\textwidth]{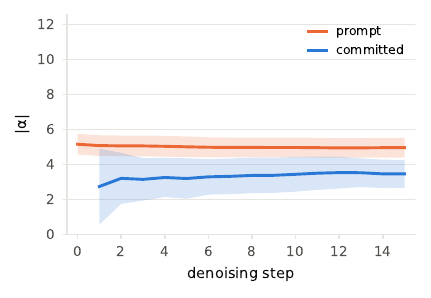} &
    \includegraphics[width=0.18\textwidth]{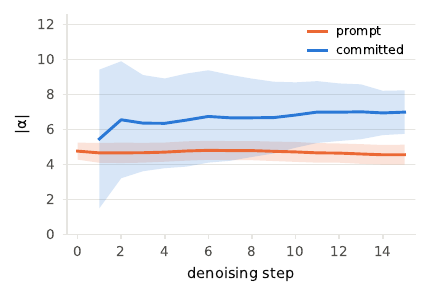} &
    \includegraphics[width=0.18\textwidth]{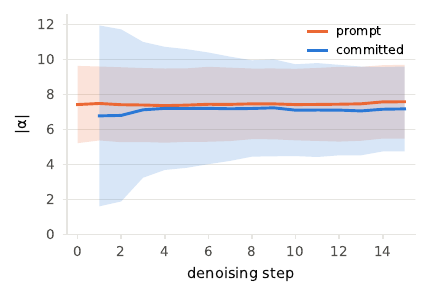} \\
  \rotatebox{90}{\footnotesize GSM8K} &
    \includegraphics[width=0.18\textwidth]{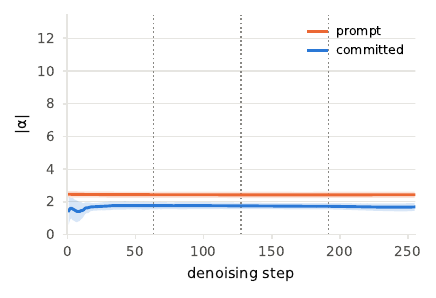} &
    \includegraphics[width=0.18\textwidth]{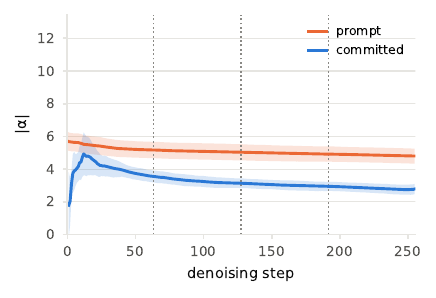} &
    \includegraphics[width=0.18\textwidth]{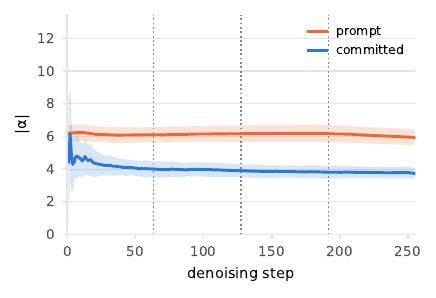} &
    \includegraphics[width=0.18\textwidth]{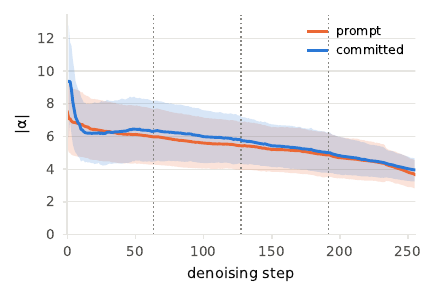} \\
  \rotatebox{90}{\footnotesize MNMT} &
    \includegraphics[width=0.18\textwidth]{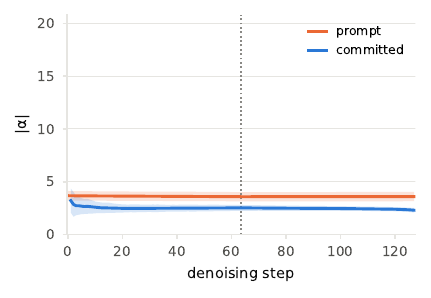} &
    \includegraphics[width=0.18\textwidth]{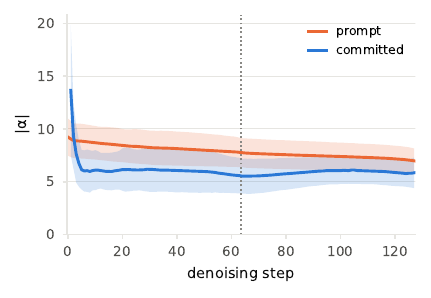} &
    \includegraphics[width=0.18\textwidth]{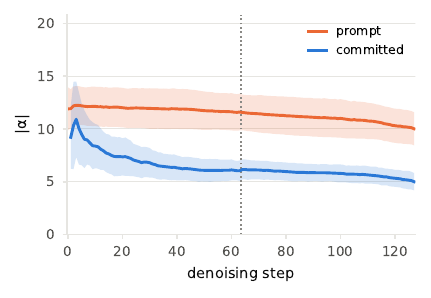} &
    \includegraphics[width=0.18\textwidth]{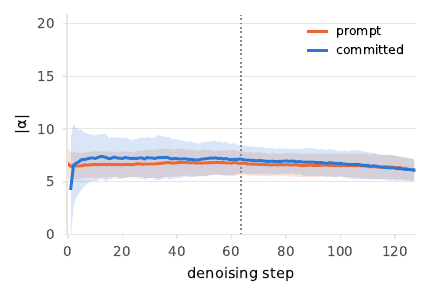} \\
  \rotatebox{90}{\footnotesize IMDb} &
    \includegraphics[width=0.18\textwidth]{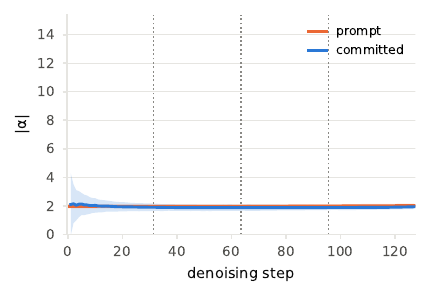} &
    \includegraphics[width=0.18\textwidth]{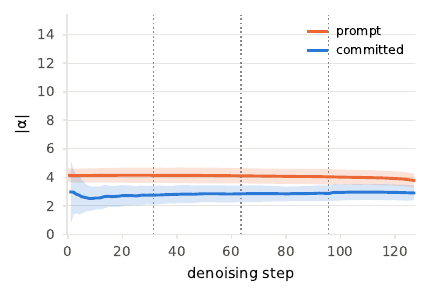} &
    \includegraphics[width=0.18\textwidth]{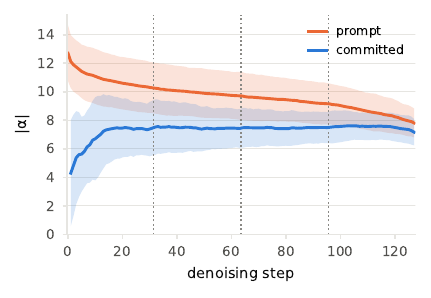} &
    \includegraphics[width=0.18\textwidth]{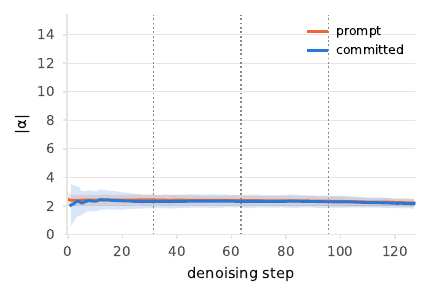} \\
  \end{tabular}
  \caption{Learned strength along the denoising trajectory, LLaDA-1.5, reference configuration
  (prompt and committed positions), seed 0, 100 inputs. Rows: tasks; columns: layers. At each
  step the coefficient is averaged over the prompt tokens of each input (orange) or over its
  committed response tokens (blue); the line is the mean of these per-input values and the band
  their standard deviation across inputs. Dotted lines mark the semi-autoregressive blocks.}
  \label{fig:time_llada}
\end{figure*}

\begin{figure*}[t]
  \centering
  \setlength{\tabcolsep}{2pt}
  \begin{tabular}{@{}c@{\,}cccc@{}}
   & \footnotesize layer 0 & \footnotesize layer 9 & \footnotesize layer 18 & \footnotesize layer 27 \\
  \rotatebox{90}{\footnotesize MMLU} &
    \includegraphics[width=0.18\textwidth]{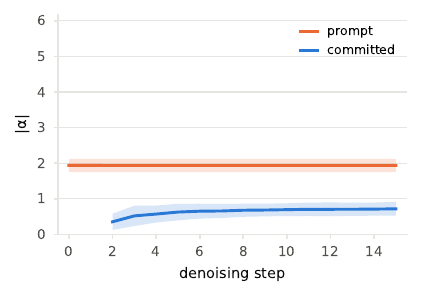} &
    \includegraphics[width=0.18\textwidth]{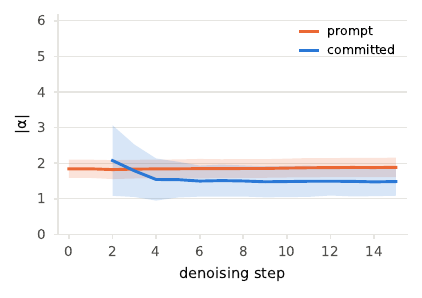} &
    \includegraphics[width=0.18\textwidth]{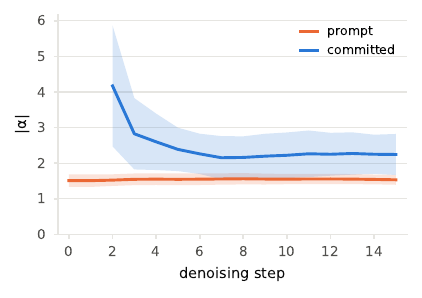} &
    \includegraphics[width=0.18\textwidth]{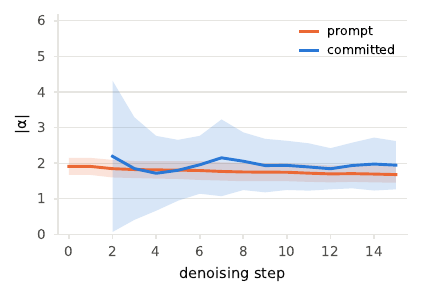} \\
  \rotatebox{90}{\footnotesize GSM8K} &
    \includegraphics[width=0.18\textwidth]{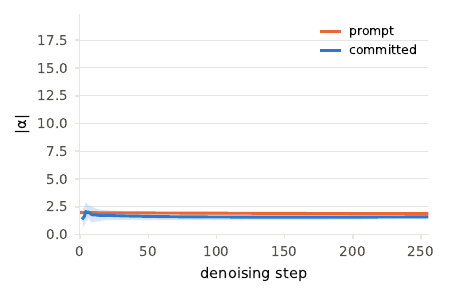} &
    \includegraphics[width=0.18\textwidth]{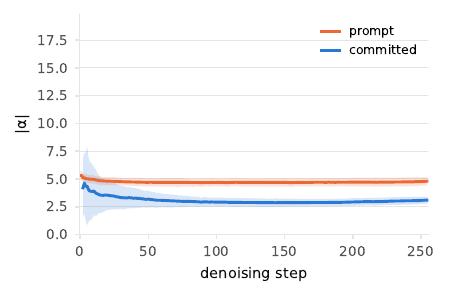} &
    \includegraphics[width=0.18\textwidth]{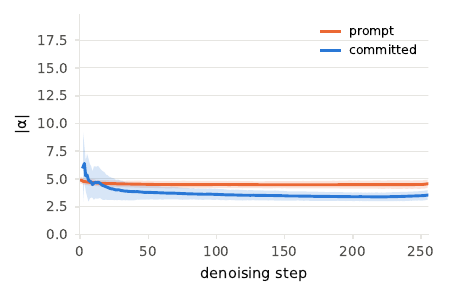} &
    \includegraphics[width=0.18\textwidth]{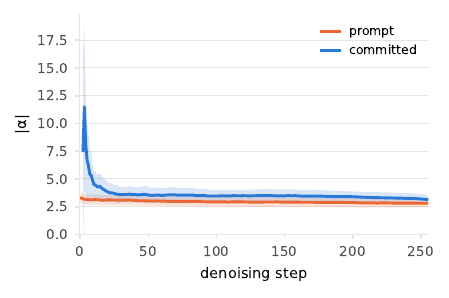} \\
  \rotatebox{90}{\footnotesize MNMT} &
    \includegraphics[width=0.18\textwidth]{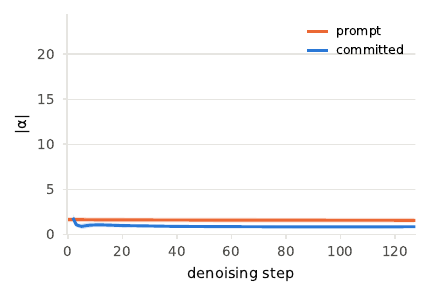} &
    \includegraphics[width=0.18\textwidth]{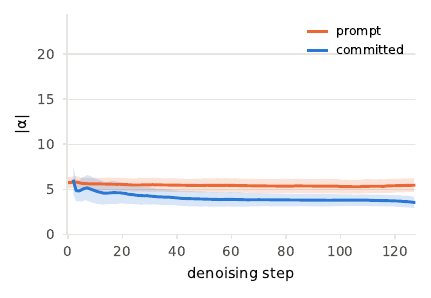} &
    \includegraphics[width=0.18\textwidth]{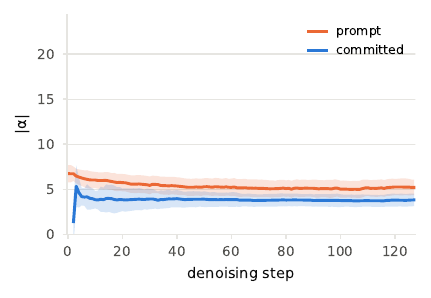} &
    \includegraphics[width=0.18\textwidth]{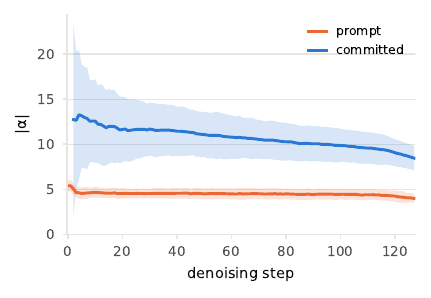} \\
  \rotatebox{90}{\footnotesize IMDb} &
    \includegraphics[width=0.18\textwidth]{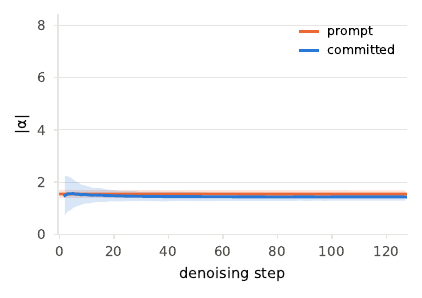} &
    \includegraphics[width=0.18\textwidth]{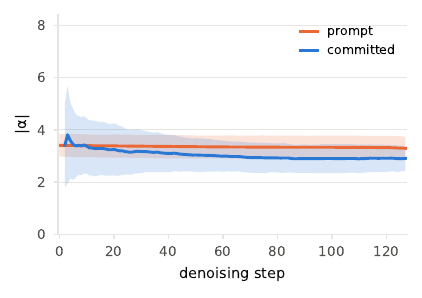} &
    \includegraphics[width=0.18\textwidth]{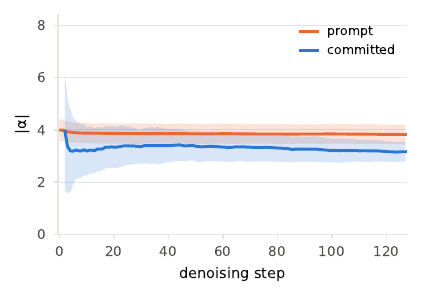} &
    \includegraphics[width=0.18\textwidth]{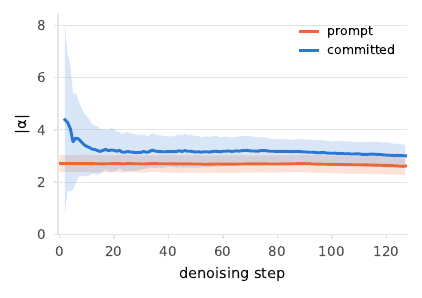} \\
  \end{tabular}
  \caption{Learned strength along the denoising trajectory, Dream-v0-Instruct-7B, reference configuration
  (prompt and committed positions), seed 0, 100 inputs. Rows: tasks; columns: layers. At each
  step the coefficient is averaged over the prompt tokens of each input (orange) or over its
  committed response tokens (blue); the line is the mean of these per-input values and the band
  their standard deviation across inputs.}
  \label{fig:time_dream}
\end{figure*}

Figures~\ref{fig:time_llada} and \ref{fig:time_dream} extend Figure~\ref{fig:time} to every task and to
four layers per model (LLaDA-1.5: 0, 10, 20, 30; Dream: 0, 9, 18, 27), and Table~\ref{tab:time}
gives the corresponding numbers. Over prompt tokens the mean strength changes by less than 4\%
along the trajectory in 26 of the 32 layer--task combinations; it decays in a few layers of the
long-generation tasks (LLaDA GSM8K layers 10 and 30, IMDb layer 20, MNMT layers 10 and 20;
Dream MNMT layer 18) and is flat on MMLU for both models. The standard deviation across inputs of the
per-input mean stays below a fifth of the mean in 30 of the 32 combinations (0.27--0.28 at
LLaDA layer 30 on MMLU and GSM8K). Over committed tokens the curve moves more while the set is
small and changes composition at every step; from the step at which a quarter of the response is
committed, the tokens already committed (fixed population, last column) change along the
trajectory as much as the growing set does, and decay in the same layers as the prompt tokens.
Within an input the picture of Figure~\ref{fig:hist} holds in every cell: the standard deviation
across the tokens of an input is 0.66 to 1.56 times their mean magnitude, and the share of negative
coefficients changes by 17 to 42 points across the four layers of Table~\ref{tab:time}. Table~\ref{tab:tokens}
reports which tokens receive the largest magnitude: template and instruction tokens receive 1.2 to
2.6 times the magnitude of the input-specific content, and the strongest token of an input lies in
the template or instruction in all LLaDA cells and on Dream MMLU; on Dream GSM8K it is punctuation
of the instruction in three inputs out of four, while on Dream IMDb it is more often punctuation
inside the review, and on Dream MNMT the template and the quote split it (58 and 42 inputs).

\setcounter{table}{9}
\begin{table}[t]
  \centering
  \small
  \begin{tabular}{@{}lcccc@{}}
  \toprule
   & top 10\% & Gini & negative & net \\
  \midrule
  LLaDA-1.5 MMLU  & 0.20 & 0.21 & 0.42 & $+0.05$ \\
  LLaDA-1.5 GSM8K & 0.17 & 0.20 & 0.45 & $+0.01$ \\
  LLaDA-1.5 MNMT  & 0.20 & 0.22 & 0.37 & $+0.11$ \\
  LLaDA-1.5 IMDb  & 0.23 & 0.23 & 0.37 & $+0.10$ \\
  \midrule
  Dream MMLU  & 0.19 & 0.19 & 0.34 & $+0.10$ \\
  Dream GSM8K & 0.19 & 0.18 & 0.50 & $-0.01$ \\
  Dream MNMT  & 0.20 & 0.22 & 0.17 & $+0.11$ \\
  Dream IMDb  & 0.20 & 0.17 & 0.33 & $+0.11$ \\
  \bottomrule
  \end{tabular}
  \caption{How the strength is distributed over the prompt tokens of an input, 100 inputs,
  seed 0, reference configuration; per token the coefficient is averaged over layers and
  steps, then every statistic is averaged over inputs. Top 10\%: share of the total
  magnitude of an input received by its ten percent most-steered tokens (0.10 if uniform).
  Gini: Gini coefficient of the per-token magnitude (0 if uniform). Negative: share of
  tokens whose averaged signed coefficient is negative. Net: signed mean of the coefficient
  over tokens, layers and steps, divided by the mean magnitude. In no cell does a token fall
  below a quarter of the mean magnitude of its input.}
  \label{tab:budget}
\end{table}
\setcounter{table}{7}

\begin{table*}[t]
  \centering
  \small
  \setlength{\tabcolsep}{4pt}
  \begin{tabular}{@{}lrccccccc@{}}
  \toprule
   & & \multicolumn{5}{c}{prompt tokens} & \multicolumn{2}{c}{committed tokens} \\
  \cmidrule(lr){3-7} \cmidrule(l){8-9}
   & layer & last/first & CV & SD/mean (inputs) & SD/mean (tokens) & negative (\%) & all & fixed \\
  \midrule
  LLaDA-1.5 MMLU & 0 & 1.00 & 0.001 & 0.11 & 0.97 & 42 & 0.95 & 1.01 \\
   & 10 & 0.96 & 0.012 & 0.11 & 1.16 & 36 & 1.06 & 1.04 \\
   & 20 & 0.96 & 0.017 & 0.12 & 0.82 & 40 & 1.10 & 1.11 \\
   & 30 & 1.02 & 0.008 & 0.28 & 0.66 & 77 & 1.00 & 0.94 \\
  LLaDA-1.5 GSM8K & 0 & 0.99 & 0.003 & 0.08 & 1.12 & 57 & 0.96 & 1.03 \\
   & 10 & 0.84 & 0.041 & 0.10 & 1.04 & 49 & 0.79 & 0.88 \\
   & 20 & 0.97 & 0.010 & 0.08 & 0.97 & 54 & 0.93 & 0.94 \\
   & 30 & 0.49 & 0.142 & 0.27 & 0.72 & 71 & 0.62 & 0.70 \\
  LLaDA-1.5 MNMT & 0 & 0.98 & 0.007 & 0.12 & 1.19 & 66 & 0.93 & 0.98 \\
   & 10 & 0.76 & 0.066 & 0.18 & 1.04 & 41 & 0.95 & 0.87 \\
   & 20 & 0.84 & 0.050 & 0.16 & 1.00 & 28 & 0.76 & 0.82 \\
   & 30 & 0.90 & 0.023 & 0.18 & 0.79 & 34 & 0.85 & 0.86 \\
  LLaDA-1.5 IMDb & 0 & 1.03 & 0.007 & 0.07 & 0.86 & 71 & 1.02 & 1.05 \\
   & 10 & 0.91 & 0.020 & 0.13 & 1.29 & 66 & 1.06 & 0.97 \\
   & 20 & 0.62 & 0.096 & 0.17 & 0.90 & 45 & 0.95 & 0.78 \\
   & 30 & 0.90 & 0.025 & 0.14 & 0.78 & 36 & 0.93 & 0.93 \\
  \midrule
  Dream MMLU & 0 & 1.00 & 0.000 & 0.10 & 1.20 & 41 & 1.14 & 1.05 \\
   & 9 & 1.02 & 0.010 & 0.14 & 0.80 & 43 & 0.96 & 1.03 \\
   & 18 & 1.02 & 0.010 & 0.10 & 0.78 & 51 & 0.94 & 0.88 \\
   & 27 & 0.88 & 0.039 & 0.14 & 0.94 & 34 & 1.08 & 0.74 \\
  Dream GSM8K & 0 & 0.95 & 0.014 & 0.06 & 0.81 & 65 & 0.99 & 0.99 \\
   & 9 & 0.90 & 0.018 & 0.08 & 1.08 & 41 & 1.03 & 1.03 \\
   & 18 & 0.94 & 0.013 & 0.07 & 0.98 & 42 & 0.95 & 1.11 \\
   & 27 & 0.85 & 0.032 & 0.14 & 0.77 & 64 & 0.88 & 0.87 \\
  Dream MNMT & 0 & 0.95 & 0.012 & 0.17 & 1.09 & 68 & 0.93 & 0.95 \\
   & 9 & 0.95 & 0.020 & 0.14 & 0.90 & 38 & 0.85 & 0.93 \\
   & 18 & 0.77 & 0.072 & 0.18 & 1.56 & 43 & 1.01 & 1.06 \\
   & 27 & 0.74 & 0.038 & 0.13 & 0.86 & 45 & 0.73 & 0.79 \\
  Dream IMDb & 0 & 1.00 & 0.001 & 0.10 & 0.88 & 25 & 0.98 & 1.00 \\
   & 9 & 0.97 & 0.007 & 0.13 & 0.94 & 21 & 0.92 & 0.97 \\
   & 18 & 0.96 & 0.006 & 0.10 & 0.98 & 47 & 0.93 & 0.93 \\
   & 27 & 0.96 & 0.008 & 0.12 & 0.77 & 57 & 0.95 & 0.90 \\
  \bottomrule
  \end{tabular}
  \caption{Numbers behind Figures~\ref{fig:time_llada} and \ref{fig:time_dream}, 100 inputs, seed 0.
  Prompt tokens: ratio between the mean strength at the last and at the first step (last/first);
  coefficient of variation of the mean along the steps (CV); standard deviation across inputs of
  the per-input mean, divided by the mean, median over steps (SD/mean, inputs); standard deviation
  across the tokens of an input, divided by the mean of that input, median over inputs and steps
  (SD/mean, tokens); share of negative coefficients at the last step, mean over inputs (negative).
  Committed tokens: last/first ratio from the step at which a quarter of the response is committed,
  for all committed tokens (all) and for the tokens already committed at that step (fixed).}
  \label{tab:time}
\end{table*}

\begin{table*}[t]
  \centering
  \small
  \setlength{\tabcolsep}{3pt}
  \begin{tabular}{@{}lclc@{}}
  \toprule
   & templ./cont. & strongest prompt token (inputs) & in template \\
  \midrule
  LLaDA-1.5 MMLU  & 1.5 & assistant (63), incorrectly (33) & 100 \\
  LLaDA-1.5 GSM8K & 1.5 & Answer (87), BOS (11) & 100 \\
  LLaDA-1.5 MNMT  & 1.6 & Translate (89), Translation (11) & 100 \\
  LLaDA-1.5 IMDb  & 2.6 & newline (77), BOS (23) & 100 \\
  \midrule
  Dream MMLU  & 1.3 & newline (100) & 100 \\
  Dream GSM8K & 1.2 & comma of the instruction (76), newline (23) & 76 \\
  Dream MNMT  & 1.5 & end-of-turn tag (45), comma in the quote (31) & 58 \\
  Dream IMDb  & 1.9 & comma in the review (66), rewrite (13) & 20 \\
  \bottomrule
  \end{tabular}
  \caption{Which tokens receive the strength, 100 inputs, seed 0, reference configuration. Per
  token the magnitude is averaged over layers and steps. Templ./cont.: mean magnitude over the
  template tokens shared by all inputs divided by the mean over the input-specific content tokens.
  Strongest prompt token: the token with the largest magnitude in each input, with the number of
  inputs in which it is the strongest, and in how many of the 100 inputs the strongest token
  belongs to the template or instruction. Word fragments are shown as the whole word.}
  \label{tab:tokens}
\end{table*}
\setcounter{table}{10}

% \clearpage
\section{Constant strengths tried}\label{sec:appendix_grids}
Table~\ref{tab:grids} lists every constant strength $a$ run in the reference configuration
for the cells of Table~\ref{tab:howmuch}, with its score. A value is eligible as best
constant only if it is coherent: parsing rate at least 0.8 on MMLU and GSM8K, at most 20\%
degenerate outputs on IMDb. The grids are coarse where the first sweep already bracketed
the optimum (steps of $2\times$ on GSM8K and MNMT); on Dream IMDb no value below 2 was run
in this configuration.

\begin{table}[t]
  \centering
  \small
  \setlength{\tabcolsep}{3pt}
  \begin{tabular}{@{}lp{5.3cm}@{}}
  \toprule
   & $a$: score \\
  \midrule
  LLaDA-1.5 MMLU  & 1: 0.34, 2: 0.37, 2.5: 0.45, 3: 0.56, \textbf{3.5: 0.61}, 4: 0.53$^{*}$ \\
  LLaDA-1.5 GSM8K & 2: 0.51, \textbf{4: 0.54}, 8: 0.00$^{*}$, 16: 0.00$^{*}$ \\
  LLaDA-1.5 MNMT  & 0.5, 1, 2, 4, 6: all 0.00 \\
  LLaDA-1.5 IMDb  & 2: 0.27, 3: 0.37, \textbf{4: 0.53}, 6: 0.37, 8: 0.00$^{*}$ \\
  \midrule
  Dream MMLU  & 1.5: 0.61, 1.75: 0.82, \textbf{2: 0.82}, 2.25: 0.81, 2.5: 0.78, 3: 0.28$^{*}$ \\
  Dream GSM8K & 0.5: 0.53, \textbf{1: 0.68}, 2: 0.56, 4: 0.00$^{*}$ \\
  Dream MNMT  & 0.25, 0.5, 1, 2, 4, 6: all 0.00 \\
  Dream IMDb  & \textbf{2: 0.65}, 2.5: 0.45$^{*}$, 3: 0.00$^{*}$ \\
  \bottomrule
  \end{tabular}
  \caption{Constant strengths tried per cell, reference configuration: accuracy (MMLU,
  GSM8K), judged both-language rate (MNMT) and halved sentiment score (IMDb), mean over
  three seeds; on IMDb each constant is a single generation, since direction and baseline
  do not depend on the seed. Bold: the best coherent value, reported in
  Table~\ref{tab:howmuch}. $^{*}$Not coherent (parsing rate below 0.8, or more than 20\%
  degenerate outputs: 46\% at Dream IMDb 2.5, 99--100\% at the largest IMDb values).
  Scores are those of the judge pass that scored the reader of the same cell.}
  \label{tab:grids}
\end{table}

\section{Strength across layers}\label{sec:appendix_cmean}
\begin{figure*}[t]
    \centering
    \begin{subfigure}[t]{0.4\textwidth}
      \centering
      \includegraphics[width=\linewidth]{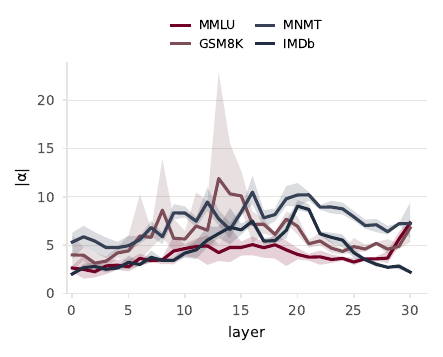}
      \caption{LLaDA-1.5}
    \end{subfigure}\hfill
    \begin{subfigure}[t]{0.4\textwidth}
      \centering
      \includegraphics[width=\linewidth]{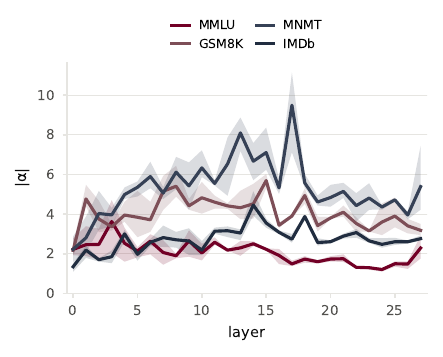}
      \caption{Dream}
    \end{subfigure}
    \caption{Strength across layers, prompt tokens, reference configuration: per layer, $|\alpha|$ averaged over the prompt tokens of an
  input and over the denoising steps, then over inputs; line: mean of three seeds, band: their range. The last layer of LLaDA-1.5 carries
  no steering and is omitted.}
    \label{fig:layers}
  \end{figure*}

\begin{figure*}[t]
  \centering
  \setlength{\tabcolsep}{2pt}
  \begin{tabular}{@{}c@{\,}cccc@{}}
   & \footnotesize MMLU & \footnotesize GSM8K & \footnotesize MNMT & \footnotesize IMDb \\
  \rotatebox{90}{\footnotesize LLaDA-1.5} &
    \includegraphics[width=0.225\textwidth]{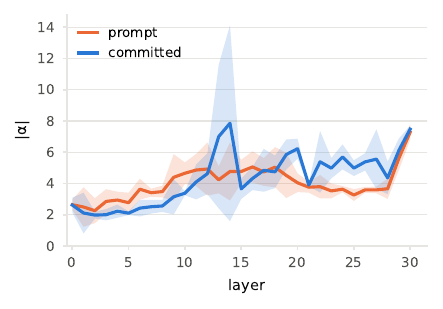} &
    \includegraphics[width=0.225\textwidth]{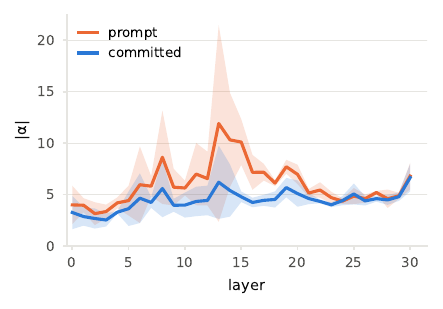} &
    \includegraphics[width=0.225\textwidth]{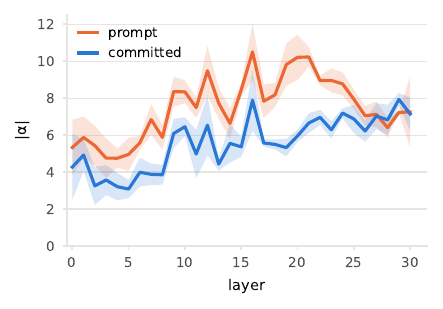} &
    \includegraphics[width=0.225\textwidth]{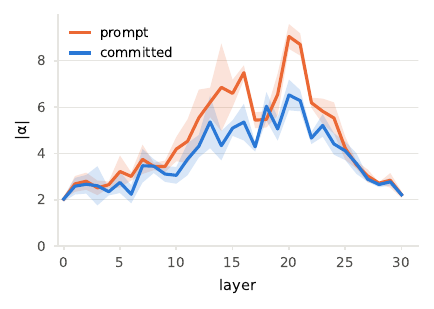} \\
  \rotatebox{90}{\footnotesize Dream} &
    \includegraphics[width=0.225\textwidth]{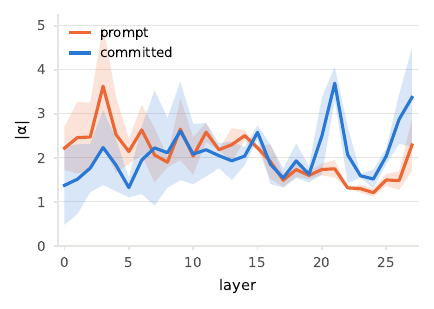} &
    \includegraphics[width=0.225\textwidth]{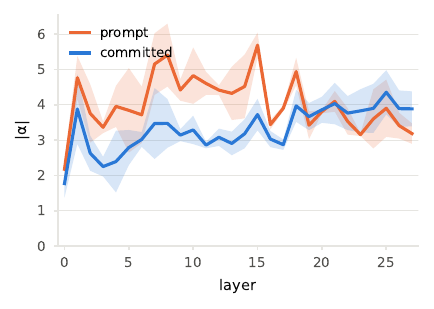} &
    \includegraphics[width=0.225\textwidth]{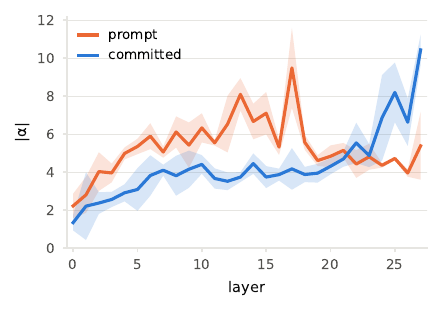} &
    \includegraphics[width=0.225\textwidth]{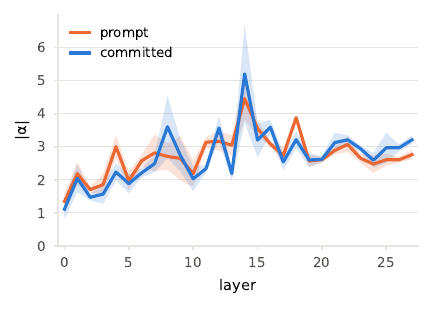} \\
  \end{tabular}
  \caption{Learned strength across layers for prompt (orange) and committed (blue) tokens,
  reference configuration, one panel per cell. For each layer the magnitude of the coefficient
  is averaged over the tokens of the region in an input and over the denoising steps (steps with
  fewer than four tokens in the region are dropped), then over the evaluation inputs; the line is
  the mean of the three training seeds and the band one standard deviation across seeds; linear
  scale. The committed set is empty at the first step and grows along the trajectory. The last
  layer of LLaDA-1.5 is not drawn.}
  \label{fig:layers_tasks}
\end{figure*}

The reader of Section~\ref{sec:method} learns one sensing vector per layer, and the strength it
assigns differs across layers in magnitude, in sign and in what is read. Figure~\ref{fig:layers}
shows the mean magnitude over prompt tokens at each layer, averaged over the three training
seeds; the per-seed profiles are reproducible in shape but not in detail. The correlation
between the log-profiles of two seeds is 0.52--0.96 on LLaDA-1.5 and 0.58--0.89 on Dream; the
peak layer moves between seeds in four cells of eight (Dream MMLU: layers 14, 3 and 3; Dream
GSM8K: 15, 8 and 7; LLaDA-1.5 MNMT: 20, 12 and 16; LLaDA-1.5 IMDb: 20, 20 and 14) and the
overall scale differs between seeds by up to $1.45\times$ (LLaDA-1.5 GSM8K), at comparable
accuracy. The sensing
vectors themselves point in different directions at different depths: the cosine between the
vectors of adjacent layers is 0.35--0.48 on LLaDA-1.5 and 0.23--0.28 on Dream, and below 0.01
in absolute value for layers eight or more apart, in all eight cells, whereas the steering
directions of adjacent layers are aligned (cosine 0.82--0.85). What changes with depth is the
reading, not the direction. Accordingly, the coefficients that distant blocks assign to the same
token are uncorrelated (adjacent layers: 0.20--0.37 on LLaDA-1.5, $-0.15$ to $0.11$ on Dream;
16 inputs), and one coefficient per token shared by all layers would retain 2--8\% of the energy
of the learned field. Figure~\ref{fig:layers_tasks} shows the profile of each cell for prompt and
committed tokens. Averaged over layers, prompt tokens receive 1.2 to 1.4 times the magnitude of
committed tokens on GSM8K and MNMT for both models and on LLaDA-1.5 IMDb, and the two regions are
within a tenth of each other on LLaDA-1.5 MMLU, Dream MMLU and Dream IMDb. On Dream the committed
profile peaks in the last layers (21--27 on MMLU, GSM8K and MNMT) whereas the prompt profile
peaks before the middle; on LLaDA-1.5 the two profiles are closer in shape.

To test whether one vector per layer is needed, we average the trained sensing vectors over the
layers (excluding the last layer of LLaDA-1.5, whose vector is zero) and apply the mean at every
layer, with the directions and the reference configuration unchanged. The mean is three to four
times shorter than the individual vectors (norm ratio 0.26--0.33) and has cosine 0.27--0.35 with
each of them. Table~\ref{tab:cmean} reports the result on LLaDA-1.5 for the two tasks that pass
through the committed text, with the baseline, the reader and the shared vector scored in one
judge pass; two seeds. At its own scale the shared vector loses most of the effect in both tasks
(paired difference against the reader: $+0.50$ on IMDb, SD $0.07$; $+0.30$ on MNMT, SD $0.10$;
same sign on both seeds). Three limits apply: the shared vector is the mean of
separately trained vectors, not a vector trained to be shared; two seeds; LLaDA-1.5 only.

\section{AI Use Statement}
We used AI coding tools to streamline the generation of the paper's visual artifacts, and writing assistants to polish parts of this manuscript.

\begin{table}[t]
  \centering
  \small
  \begin{tabular}{@{}llccc@{}}
  \toprule
   & seed & base & reader & shared \\
  \midrule
  IMDb & 0 & 0.20 & \textbf{0.79} & 0.25 \\
       & 1 & 0.20 & \textbf{0.69} & 0.24 \\
  MNMT & 0 & 0.00 & \textbf{0.37} & 0.00 \\
       & 1 & 0.00 & \textbf{0.23} & 0.00 \\
  \bottomrule
  \end{tabular}
  \caption{One sensing vector shared by all layers (shared), LLaDA-1.5, reference configuration,
  seeds 0 and 1: halved sentiment score (IMDb) and judged both-language rate (MNMT), one judge
  pass for the arms of a row. Bold: the reader.}
  \label{tab:cmean}
\end{table}

\end{document}